\documentclass[10pt,twocolumn,letterpaper]{article}

\usepackage[pagenumbers]{cvpr} 
\usepackage{tabularx}
\usepackage{multirow}
\usepackage{multicol}
\definecolor{cvprblue}{rgb}{0.21,0.49,0.74}
\usepackage[pagebackref,breaklinks,colorlinks,allcolors=cvprblue]{hyperref}

\def\confName{CVPR}
\def\confYear{2027}

\title{Invers3R: Streaming Scene-scale Inverse Rendering}

\author{
Jinnyeong Kim \quad Yonghee Oh \quad Hoon-Gyu Chung \quad Seung-Hwan Baek\\
POSTECH\\
{\tt\small \{wlssud0701, dhdydgml1019, hgchung, shwbaek\}@postech.ac.kr}
}

\begin{document}

\maketitle

\begin{abstract}
Inverse rendering recovers scene geometry and spatially varying reflectance from images. Conventional inverse rendering pipelines first capture all images and then process the collected data to reconstruct geometry and reflectance. This separation makes the results available only after the acquisition session.
We address this limitation by proposing Invers3R, the first scene-scale streaming inverse rendering method, which updates reconstruction results as new observations arrive. This allows intermediate results to be inspected during acquisition and enables online applications. Invers3R takes unposed image streams as input and estimates an updated pointcloud with each incoming image, assigning albedo, surface normal, metallicity, and roughness to each 3D point. Invers3R extends a multi-layer 3D memory with appearance features.
To train and evaluate Invers3R, we built and released a large-scale, realistic synthetic dataset and collected a real-world evaluation dataset. We found that Invers3R not only estimates accurate reflectance parameters but also improves 3D reconstruction accuracy. Using Invers3R, we demonstrate new applications in future-view relighting and material-aware robotic reasoning.
\end{abstract}    

\section{Introduction}
\label{sec:introduction}

Inverse rendering recovers scene geometry and spatially varying reflectance from images. Recent advances include analysis-by-synthesis approaches~\cite{tensoir,liang2024gs,gu2024IRGS,jiang2024gaussianshader,wang2024inverse} and feed-forward methods~\cite{wu2025mvinverse,karpikova2026invsplat,
choi2025mairimprovingmultiviewattention,ke2025marigold}. Despite this progress, many existing methods separate image acquisition from reconstruction: images are collected first and processed afterward. As a result, the current reconstruction is not available during acquisition
, limiting interactive capture and online applications that require an up-to-date scene representation such as in robotic perception and reasoning.

\begin{figure}[!t]
    \includegraphics[width=\linewidth]{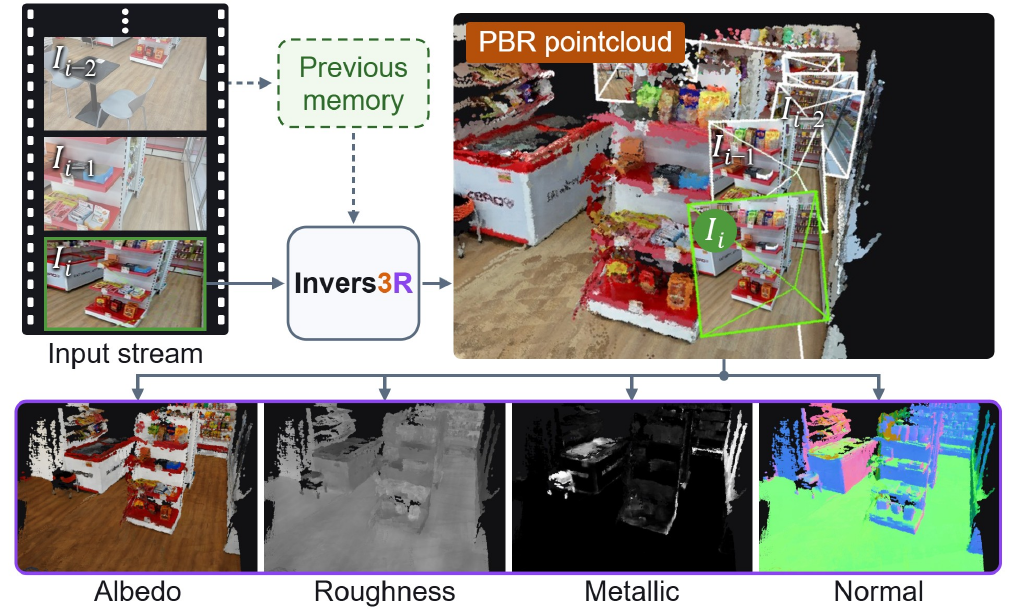}
    \captionof{figure}{
\textbf{Overview.} Invers3R processes a stream of unposed images and incrementally reconstructs a scene-level PBR pointcloud containing geometry and reflectance attributes. As new observations arrive, Invers3R updates the scene representation and extends the PBR point cloud to newly observed areas.
    }
    \label{fig:teasor}
    \vspace{-5mm}
\end{figure}
    
Streaming reconstruction tackles this problem by enabling  each incoming image to update the reconstruction. 
In this domain, geometry-only reconstruction methods such as MUSt3R and CUT3R~\cite{cabon2025must3r,wang2025cut3r} reconstruct geometry on the fly from unposed image streams.
While RGBX-Next~\cite{zeng2026rgbxnext} predicts image-domain depth and reflectance at each frame, it does not build a globally registered 3D scene. LIRM~\cite{li2025lirm} progressively reconstructs geometry and reflectance, but for posed images capturing a single object. 



We present \emph{Invers3R}, a scene-scale streaming inverse rendering method for unposed image streams. To our knowledge, Invers3R is the first streaming method that incrementally recovers globally registered scene geometry and spatially varying reflectance. Building on the multi-layer memory of MUSt3R~\cite{cabon2025must3r}, Invers3R stores appearance features together with geometric features. 
The memory-conditioned decoder states are processed by a 3D head that predicts globally registered pointmaps and a PBR head that estimates surface normals, albedo, roughness, and metallicity. Together, these predictions form a scene-scale PBR point cloud that is updated with each incoming frame. 


Training Invers3R requires continuous multi-view sequences with dense geometry and PBR supervision, which are difficult to acquire in real scenes. We therefore collect real-world multi-view sequences and use them both as references for constructing realistic synthetic scenes and for qualitative evaluation. Guided by these captures, we build scene-scale environments with Infinigen Indoors~\cite{raistrick2024infinigenindoorsphotorealisticindoor}, and complement them with adapted scenes and assets from HSSD~\cite{khanna2024habitat} and ABO~\cite{collins2022abodatasetbenchmarksrealworld}. We render sequences from real-guided Infinigen scenes and adapted HSSD
and ABO assets, and supplement them with released InteriorVerse~\cite{zhu2022learningbasedinverserenderingcomplex} views, forming a large-scale training dataset for streaming inverse rendering.

Experiments on synthetic scenes and real captures show that Invers3R achieves competitive performance with the evaluated inverse-rendering baselines, including non-streaming methods.
Beyond recovering reflectance, Invers3R also show competitive 3D reconstruction accuracy with the evaluated reconstruction baselines.
We further demonstrate how the recovered scene geometry and materials support future-view relighting and material-aware robotic reasoning.


We further extend Invers3R to accept near-infrared (NIR) observations alongside RGB images. Active NIR illumination is commonly used in robotic and automotive vision under low ambient light~\cite{kim2025pixel}. Incorporating NIR observations improves robustness under varying ambient illumination, extending Invers3R to more challenging capture conditions.


Our contributions are as follows.
\begin{itemize}
    \item We introduce Invers3R, a framework for scene-scale streaming inverse rendering from unposed image streams. By extending multi-layer memory to accumulate geometry and reflectance evidence, it incrementally reconstructs a globally registered pointcloud with PBR attributes.

    \item We construct and release a large-scale synthetic dataset with  geometry and reflectance supervision for continuous multi-view camera trajectories.

    \item We demonstrate improved inverse rendering and 3D reconstruction accuracy on synthetic scenes and real captures, and show applications in relighting for robotic navigation and material-aware robotic reasoning.

    \item We extend Invers3R to incorporate active NIR alongside RGB images, improving the robustness of streaming inverse rendering under diverse ambient illuminations.

\end{itemize}

\section{Related Work}
\label{sec:related}

\begin{figure*}[!t]
 \includegraphics[width=\textwidth]{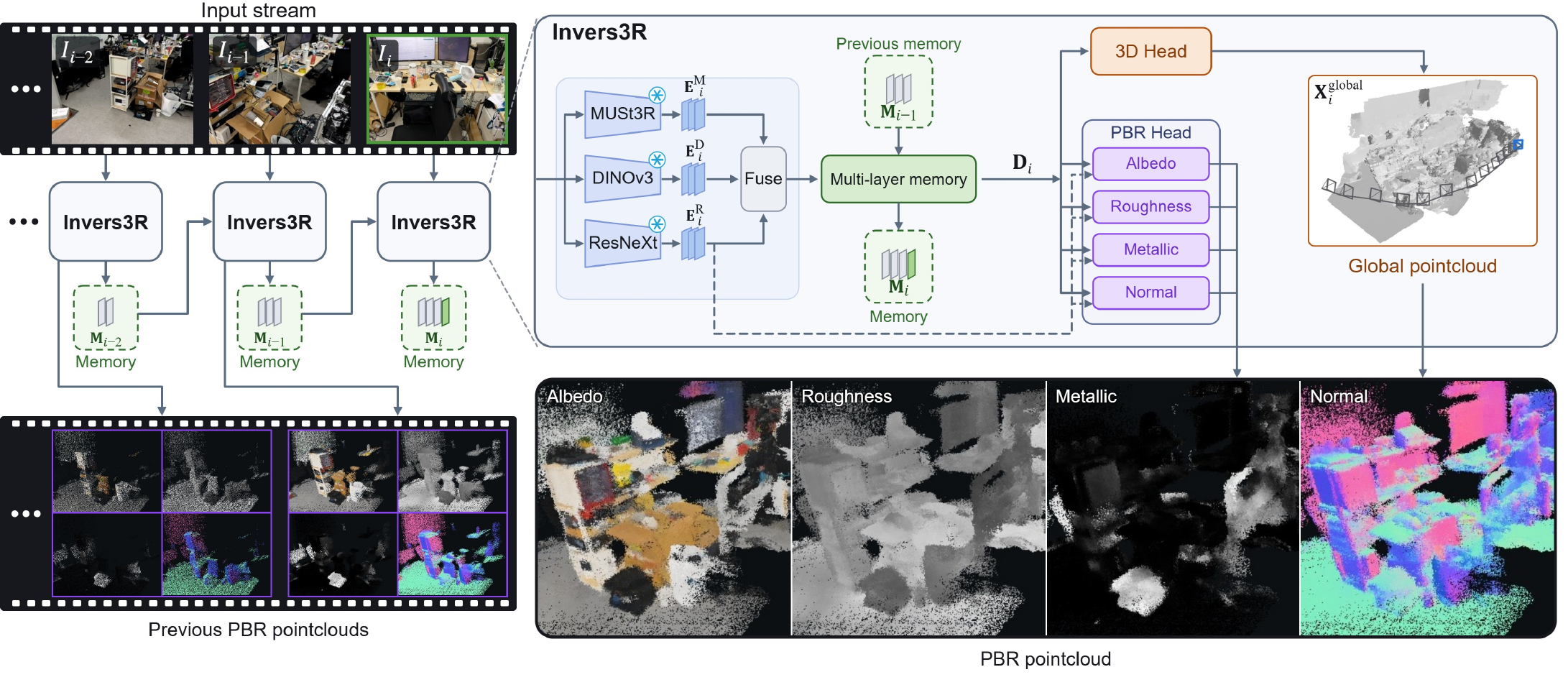}
 \vspace{-6mm}
 \caption{\textbf{Method overview.}
At each step, Invers3R encodes the current frame and combines its features with the multi-layer memory from previous observations. The decoder updates the memory and predicts globally registered geometry together with albedo, roughness, metallicity, and surface normals. The predicted geometry and reflectance are combined to form a scene-level PBR pointcloud that grows as new frames arrive.
 \vspace{-4mm}
 }
 
 \label{fig:method}
\end{figure*}

\paragraph{Inverse rendering.}
Analysis-by-synthesis methods recover scene properties by fitting a differentiable rendering model to multi-view observations. 
They utilize neural fields~\cite{srinivasan2021nerv,nerfactor,physg,yao2022neilf,tensoir,invrender}, meshes~\cite{nvdiffrec,hasselgren2022nvdiffrecmc,sun2023neural}, or point- and Gaussian-based representations~\cite{R3DG2023,jiang2024gaussianshader,chung2024differentiable,gu2024IRGS,chung2025differentiable}.
Diffusion priors enable disentanglement of materials from illumination~\cite{chen2024intrinsicanything,litman2025materialfusion,kocsis2026intrinsic}, while reconstruction still requires fitting the model to each scene.
Feed-forward methods learn to estimate geometry and materials directly from large datasets. 
Single-image feed-forward methods predict intrinsic maps using convolutional or transformer networks~\cite{indoorir,zhu2022learningbasedinverserenderingcomplex,zhu2022irisformer} or estimate them through conditional generation~\cite{kocsis2024intrinsic,zeng2024rgbx,ke2025marigold}.
Multi-view methods exploit cross-view information to improve multi-view consistency~\cite{choi2025mairimprovingmultiviewattention,li2025idarb,wu2025mvinverse,karpikova2026invsplat}.
These methods are constrained for a fixed set of input views and must be rerun when a new views are added.
DiffusionRenderer~\cite{DiffusionRenderer} estimates temporally coherent geometry and material buffers from video clips,
and RGBX-Next~\cite{zeng2026rgbxnext} extends G-buffer estimation for streaming video. 
Ha et al.~\cite{ha2020progressive} recover the shape and spatially varying reflectance of deforming objects from RGB-D observations. LIRM~\cite{li2025lirm} refines the geometry and materials of an
object as additional posed views become available. In contrast, Invers3R incrementally reconstructs scene-level geometry and materials from a stream of unposed RGB frames.

\paragraph{Memory-based scene reconstruction.}

Recent 3D foundation models estimate 3D geometry from unposed images without per-scene optimization.
DUSt3R~\cite{wang2024dust3r} predicts dense point maps from image pairs, and MASt3R~\cite{mast3r_eccv24} extends this framework with dense feature matching. 
VGGT~\cite{wang2025vggt},
$\pi^3$~\cite{wang2026pi3permutationequivariantvisualgeometry}, and MapAnything~\cite{keetha2026mapanything} jointly infer geometry across multiple views. 
Other feed-forward methods predict Gaussian representations for novel-view synthesis~\cite{charatan2024pixelsplat,Chen_2024mvsplat,xu2025depthsplat,ye2024noposplat,xu2026resplat}.

For online reconstruction, memory-based methods retain scene information across observations. Spann3R~\cite{wang2025span3r} stores geometric information in a spatial memory, while CUT3R~\cite{wang2025cut3r} updates a persistent recurrent state.
MUSt3R~\cite{cabon2025must3r} caches tokens at multiple decoder layers, allowing incoming frames to attend to earlier observations.
PanSt3R~\cite{zust2025panst3r} combines MUSt3R's geometric features with image features for multi-view panoptic segmentation.
These methods suffer from inaccurate geometry reconstruction in region with view dependent appearance.
We build on MUSt3R's memory and add prediction heads for physically based material parameters, so that geometry and materials are estimated from the same accumulated scene context.

\section{Network Architecture}
\label{sec:method}
Given a stream of RGB images of a static scene, Invers3R estimates PBR maps and geometry for each incoming frame. 
The PBR maps encode albedo, roughness, metallicity, and surface normals, while the geometry is represented as a pointmap in a global coordinate system. We accumulate the per-frame predictions in this coordinate system to obtain a relightable PBR pointcloud. Invers3R operates without requiring camera intrinsics or poses as input.

We build our framework on MUSt3R~\cite{cabon2025must3r} and retain its multi-layer memory mechanism. 
To incorporate reflectance cues, we add two additional encoders and fuse their features into the token passed to the memory, which accumulates both reflectance and geometric features across frames. 
We adopt the DPT-based prediction heads of MVInverse~\cite{wu2025mvinverse} to decode PBR
attributes from the memory-conditioned features. (Fig.~\ref{fig:method}).



\paragraph{Encoders and feature fusion.}
\label{sec}
For each frame $I_i$, we use the ViT-L encoder of MUSt3R to obtain geometry-oriented tokens
$\mathbf{E}^{\mathrm{M}}_i=\textsc{MUSt3R}(I_i)$.
We additionally extract image features using two frozen encoders:
\begin{align}
\mathbf{E}^{\mathrm{D}}_i &= \textsc{DINOv3}(I_i), \label{eq}\\
\mathbf{E}^{\mathrm{R}}_i &= \textsc{ResNeXt}(I_i). \label{eq}
\end{align}
DINOv3~\cite{simeoni2025dinov3} provides semantic image features, while
ResNeXt-101~\cite{Xie2016resnext} provides multi-scale spatial features.
We combine the three feature streams using a learned fusion module,
$\textsc{Fuse}$:
\begin{equation}
\widetilde{\mathbf{E}}_i =
\textsc{Fuse}\left(
\mathbf{E}^{\mathrm{M}}_i,
\mathbf{E}^{\mathrm{D}}_i,
\mathbf{E}^{\mathrm{R}}_i
\right).
\label{eq:fusion}
\end{equation}
The fusion module aligns the auxiliary features with the MUSt3R token representation. The fused tokens are then passed to the multi-layer memory.
The detailed architecture of $\textsc{Fuse}$ is provided in the supplementary material.

\paragraph{Multi-layer memory decoder.}
\label{sec:streaming}
We adopt the memory decoder and streaming mechanism of MUSt3R~\cite{cabon2025must3r}. At step $i$, the fused tokens $\widetilde{\mathbf{E}}_i$ are decoded by cross-attending to the memory $\mathbf{M}_{i-1}$:
\begin{equation}
\mathbf{D}_i =
\textsc{Decoder}\!\left(
\widetilde{\mathbf{E}}_i,\mathbf{M}_{i-1}
\right),
\qquad
\mathbf{M}_i =
[\mathbf{M}_{i-1};\mathbf{D}_i],
\label{eq:memory_update}
\end{equation}
where $\mathbf{D}_i$ denotes the decoder states of the current frame retained at the corresponding decoder layers, and $[\,\cdot\,;\,\cdot\,]$ denotes concatenation. The memory is empty before the first frame is processed. Because $\widetilde{\mathbf{E}}_i$ contains both geometric and appearance features, $\mathbf{M}_i$ accumulates both types of information across observations.

\paragraph{Streaming}
During streaming, each incoming frame is processed once to update the multi-layer memory and predict the geometry and PBR attributes of the current view. The cached states of previous views are not modified during this causal update. For online inference, we retain the full scene memory while restricting downstream multi-view decoding to the most recent $K$ observations, bounding the per-update computation as the stream grows. All observed views can optionally be re-decoded using the latest memory for global refinement, without writing the resulting states back to memory.

\paragraph{3D and PBR heads.}
\label{sec:heads}
The same 3D and PBR heads are applied to each decoded view,
whether selected from the recent $K$ observations for online
inference or from all observed views for global refinement.
For simplicity, the equations below describe a single decoded view.

Using the 3D head of MUSt3R, we predict a global pointmap, a local pointmap, and a confidence map from the decoder states $\mathbf{D}_i$:
\begin{equation}
  \left(
  \mathbf{X}_i^{\mathrm{global}},
  \mathbf{X}_i^{\mathrm{local}},
  \mathbf{C}_i
  \right)
  =
  \textsc{Head}^{\mathrm{3D}}\!\left(\mathbf{D}_i\right).
\label{eq:3dhead}
\end{equation}
The global pointmap $\mathbf{X}_i^{\mathrm{global}}$ gives the 3D position of each pixel in the shared reference coordinate system, while the local pointmap $\mathbf{X}_i^{\mathrm{local}}$ represents the same pixels in the coordinate system of camera $i$. 
Camera pose can be recovered by aligning the local and global pointmaps with a $\mathrm{Sim}(3)$ transformation.
The globally registered pointmaps are combined across frames to form the scene-level pointcloud.

We use a DPT-based head to predict the PBR maps:
\begin{equation}
\left(
\mathbf{A}_i,
\mathbf{N}_i,
\boldsymbol{\rho}_i,
\boldsymbol{\mu}_i
\right)
=
\textsc{Head}^{\mathrm{PBR}}
\left(
\mathbf{D}_i,
\mathbf{E}^{\mathrm{R}}_i
\right).
\label{eq:pbr_head}
\end{equation}
Here, $\mathbf{A}_i$, $\mathbf{N}_i$, $\boldsymbol{\rho}_i$, and $\boldsymbol{\mu}_i$ denote albedo, surface normals, roughness, and metallicity for frame $i$, respectively, with $\mathbf{N}_i$ expressed in the current camera coordinate system. The PBR head takes the memory-conditioned decoder states $\mathbf{D}_i$ and incorporates the multi-scale ResNeXt features $\mathbf{E}^{\mathrm{R}}_i$ through skip connections. The contribution of this direct ResNeXt feature path is evaluated in Sec.~\ref{sec:ablation}.

To construct the scene-level PBR point cloud, we assign the predicted albedo, roughness, metallicity, and surface normal to each valid point in $\mathbf{X}^{\mathrm{global}}_i$. 
We rotate predicted normals into the shared reference frame.
New observations extend the point cloud during causal streaming, while selected views can be re-decoded under the latest memory to update their geometry and PBR attributes.


\paragraph{Training.}
\label{sec:training}
We supervise the global and local pointmaps $\mathbf{X}_i^{\mathrm{global}}$ and $\mathbf{X}_i^{\mathrm{local}}$ using the 3D loss $\mathcal{L}_{\mathrm{3D}}$ of MUSt3R~\cite{cabon2025must3r}. For PBR supervision, we use per-pixel $L_1$ losses for albedo, roughness, and metallicity, denoted by $\mathcal{L}_{A}$, $\mathcal{L}_{\rho}$, and $\mathcal{L}_{\mu}$, and a cosine loss $\mathcal{L}_{N}$ for surface normals. Each PBR loss is computed over its valid pixels provided by the synthetic training data and normalized by the number of valid pixels. The total objective is
\begin{equation}
\mathcal{L}
=
\mathcal{L}_{\mathrm{3D}}
+\lambda_A\mathcal{L}_{A}
+\lambda_N\mathcal{L}_{N}
+\lambda_\rho\mathcal{L}_{\rho}
+\lambda_\mu\mathcal{L}_{\mu}.
\label{eq:loss}
\end{equation}
The MUSt3R, DINOv3, and ResNeXt encoders remain frozen, while the memory decoder, 3D head, and PBR head are trained. Loss weights and the training schedule are provided in the supplementary material.

\paragraph{RGB--NIR extension.}
When a pixel-registered NIR image $I_i^{\mathrm{NIR}}$ captured under active NIR illumination is available, we process the RGB and NIR images separately with each of the three encoders. This produces RGB and NIR features
$\mathbf{E}_i^{x}$ and $\mathbf{E}_i^{x,\mathrm{NIR}}$, respectively, for
$x\in\{\mathrm{M},\mathrm{D},\mathrm{R}\}$.
For each encoder, we concatenate the two features and combine them with an encoder-specific MLP:
\begin{equation}
\widetilde{\mathbf{E}}_i^{x}
=
\textsc{Mix}^{x}\!\left(
[\mathbf{E}_i^{x};\mathbf{E}_i^{x,\mathrm{NIR}}]
\right),
\qquad
x\in\{\mathrm{M},\mathrm{D},\mathrm{R}\}.
\label{eq:rgb_nir}
\end{equation}
The resulting RGB--NIR features replace the corresponding RGB-only features in Eq.~\ref{eq:fusion} and are fused before being passed to the multi-layer memory. Thus, NIR information propagates through the same streaming architecture to both the 3D and PBR heads.
\label{sec:imaging}


\begin{figure}[!t]
\includegraphics[width=\linewidth]{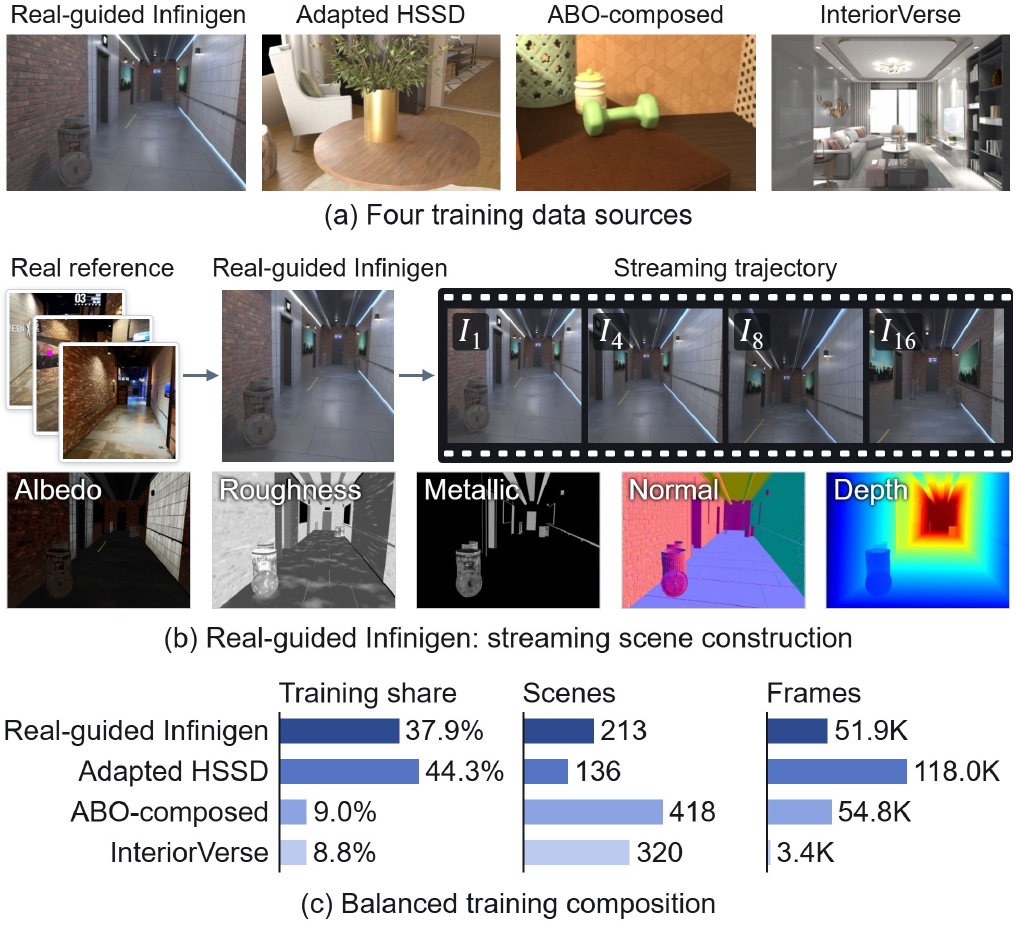}
\caption{\textbf{Dataset construction.}
(a) Representative training samples from the real-guided Infinigen, adapted HSSD, ABO-composed, and InteriorVerse subsets.
(b) Real captures guide the scene configuration, followed by rendering continuous trajectories with dense PBR supervision.
(c) Composition of the training data across the synthetic subsets. We balance their training sampling.
}
\label{fig:dataset}
\vspace{-4mm}
\end{figure}


\begin{figure*}[!t]
    \centering
    \includegraphics[width=\textwidth]{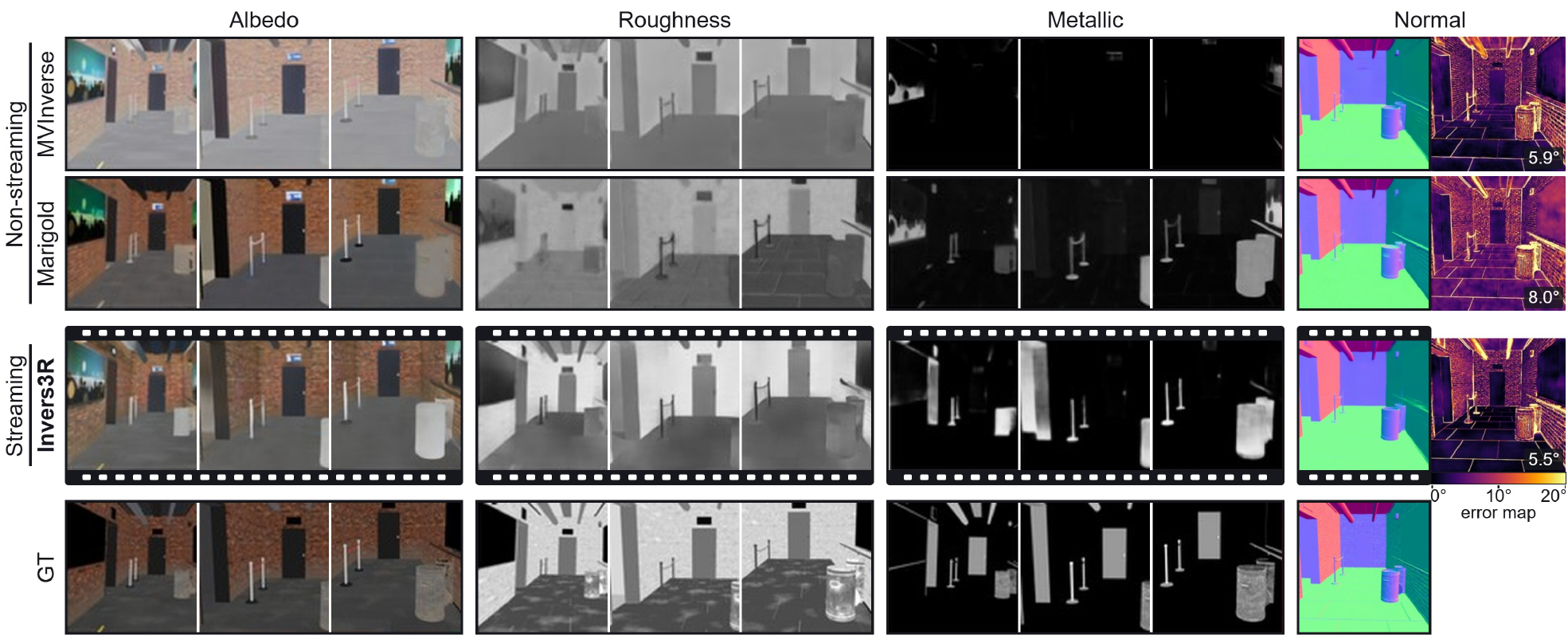}
    \vspace{-6mm}
\caption{\textbf{Qualitative evaluation of inverse rendering on a synthetic dataset.}
Our method enables accurate and view consistent reconstruction of sequential frames, outperforming baselines: MVInverse~\cite{wu2025mvinverse} and Marigold-IID~\cite{ke2025marigold}.
    }
       \vspace{-2mm}
    \label{fig:comparison_synth}
\end{figure*}
\section{Dataset Construction}
\label{sec:data}




Training Invers3R requires scene-scale image streams with dense PBR supervision for each frame, which are difficult to obtain from real captures. We construct our training data from three renderable 3D sources---Infinigen, HSSD, and ABO---and pre-rendered InteriorVerse views. Representative samples from the subsets are shown in Fig.~\ref{fig:dataset}(a).

\paragraph{Real-guided Infinigen scenes.}
Infinigen Indoors~\cite{raistrick2024infinigenindoorsphotorealisticindoor} can procedurally generate diverse indoor environments, but its generated scenes do not always reflect the layouts and appearance distributions encountered in our real captures.
We therefore construct a real-guided subset of Infinigen scenes. 
We first collect more than 100 real indoor scenes using a mobile phone at $5\,\mathrm{fps}$ and use them as visual references for synthetic scene construction. Real-data evaluation is performed on a separate set of scenes not used for this guidance.
Using these captures as visual references, agents analyze room layout, object composition, materials, and lighting, and generate scene-construction plans. 
The scenes are then assembled using procedural Infinigen assets together with selected objects from HSSD~\cite{khanna2024habitat} and ABO~\cite{collins2022abodatasetbenchmarksrealworld}. 
The agents iteratively compare rendered views with the reference images and revise object placement and scene appearance to better match the real reference. 
We finally render continuous trajectories with dense geometry and PBR supervision, including both local trajectories with small viewpoint changes and scene-scale walking trajectories. Fig.~\ref{fig:dataset}(b) illustrates real-guided construction process.

\paragraph{Adapted HSSD scenes.}
We used 136 residential scenes from HSSD~\cite{khanna2024habitat}, with diverse layouts and assets. To use these scenes for inverse rendering training, we complete missing material annotations for instances whose roughness or metallicity is unavailable. 
We infer coarse material categories from object and material names using keyword and regular-expression rules and assign corresponding PBR parameters. 
Instances that cannot be assigned reliably are marked with an invalid mask and excluded from material supervision. 
We then render the same trajectory-generation protocol used for the Infinigen scenes, with dense geometry and PBR annotations.
\vspace{-4mm}

\paragraph{ABO-composed scenes.}
ABO~\cite{collins2022abodatasetbenchmarksrealworld} provides object-level assets with PBR parameters rather than complete scenes. 
We group multiple ABO objects into compact indoor arrangements and render them with object-centric camera trajectories. 

\vspace{-4mm}

\paragraph{InteriorVerse sequences.}
InteriorVerse~\cite{zhu2022learningbasedinverserenderingcomplex} provides pre-rendered views rather than 3D scenes that we re-render. We use the released images and material annotations directly and group nearby viewpoints into short sequences. 

\paragraph{Supervision.}
For Infinigen, HSSD, and ABO, we render each trajectory with dense ground truth for albedo, roughness, metallicity, surface normals, depth, and validity masks; active NIR is additionally rendered for the RGB--NIR extension. InteriorVerse uses its released image-space observations and annotations directly. Fig.~\ref{fig:dataset}(c) summarizes the resulting training-data composition and statistics.

\begin{figure*}
    \centering
    \includegraphics[width=\textwidth]{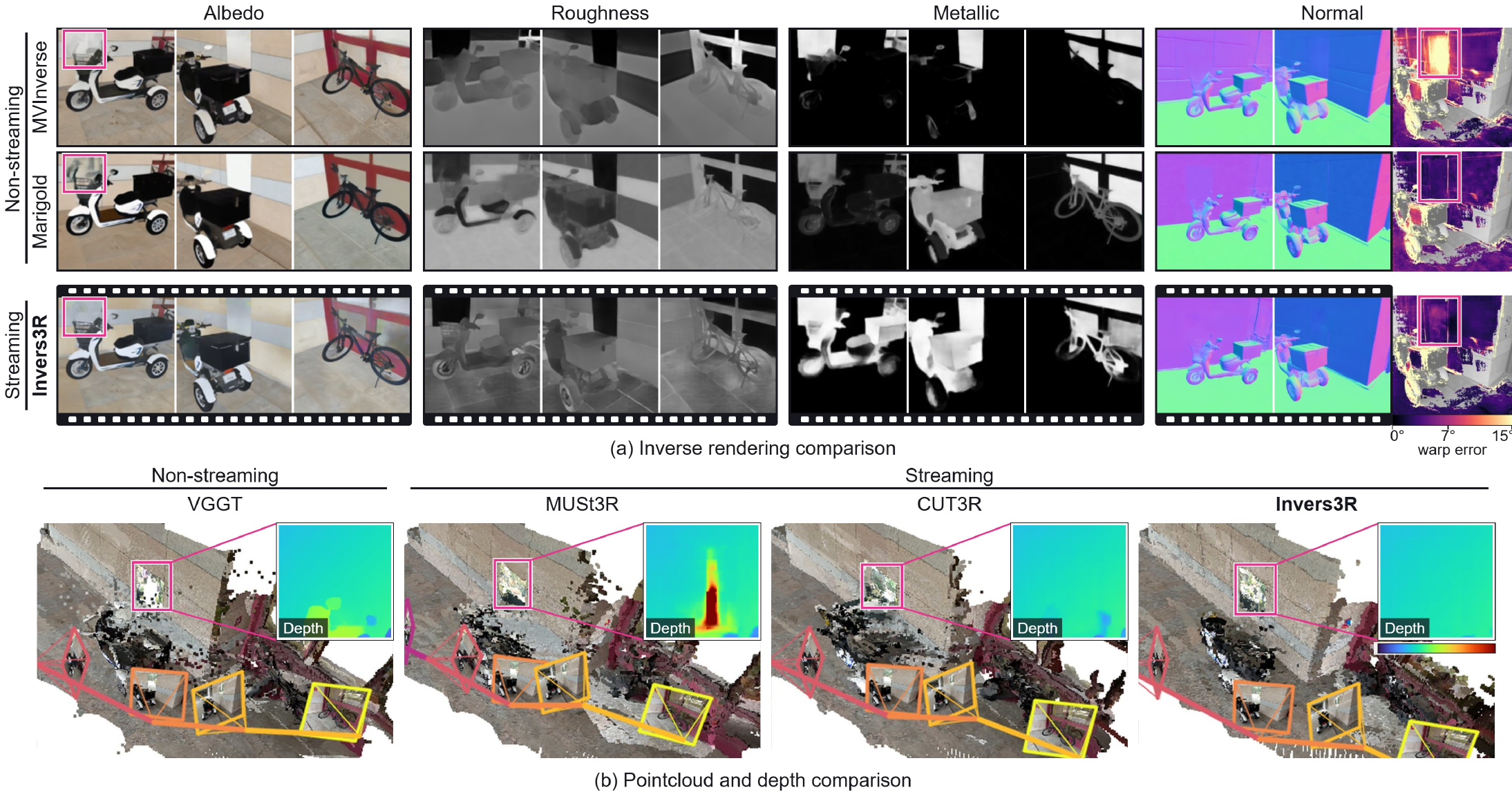}
    \vspace{-8mm}
    \caption{\textbf{Qualitative evaluation on a real dataset.}
    (a) Invers3R predicts more view-consistent PBR maps of real-world sequences than MVInverse and Marigold-IID. We also report a multi-view consistency error for surface normals by warping the predicted normal map from the first view into the second view. Lower error indicates better consistency.
   (b) We compare point clouds and depth maps reconstructed from the same real-world sequence by VGGT, MUSt3R, CUT3R, and Invers3R. Near the glossy wall, baselines estimate inaccurate points behind the surface, while Invers3R recovers a cleaner wall surface.
    }
    \label{fig:comparison}
    \vspace{-4mm}
\end{figure*}

\section{Experiments}
\label{sec:experiments}

\begin{table}[!t]
    \centering
    \footnotesize
    \setlength{\tabcolsep}{4pt}
    \begin{tabular*}{\columnwidth}{@{\extracolsep{\fill}}l|cccc@{}}
    \toprule
   Method & Albedo$\uparrow$ & Roughness$\downarrow$ & Metallic$\downarrow$ & Normal$\downarrow$ \\
\midrule
RGB$\leftrightarrow$X~\cite{zeng2024rgbx}           & 14.96 & 0.243 & 0.068 & 19.35 \\
DiffusionRenderer~\cite{DiffusionRenderer}  & 15.28 & 0.215 & 0.219 & 18.15 \\
Marigold-IID~\cite{ke2025marigold}                & 16.74 & 0.189 & 0.068 & 13.23 \\
MVInverse~\cite{wu2025mvinverse}                  & 17.90 & 0.164 & 0.048 & 11.97 \\
\midrule
\textbf{Invers3R }                            & \textbf{18.78} & \textbf{0.137} & \textbf{0.044} & \textbf{10.91} \\
    \bottomrule
    \end{tabular*}
    \caption{\textbf{Quantitative evaluation of inverse rendering}.
    }
    \label{tab:pbr}

\centering
\footnotesize
\begin{tabular*}{\columnwidth}{@{\extracolsep{\fill}}l|cccc@{}}
\toprule
Method & Accuracy$\downarrow$ & Completeness$\downarrow$ & CD$\downarrow$ & AbsRel$\downarrow$ \\
\midrule

VGGT~\cite{wang2025vggt}
& 0.241 & 0.282 & 0.261 & 0.075 \\

MUSt3R~\cite{cabon2025must3r}
& 0.310 & 0.679 & 0.494 & 0.115 \\
CUT3R~\cite{wang2025cut3r}
& 0.277 & 0.291 & 0.284 & 0.127 \\
\midrule
\textbf{Invers3R}
& \textbf{0.231}
& \textbf{0.280}
& \textbf{0.255}
& \textbf{0.074} \\

\bottomrule
\end{tabular*}
\caption{\textbf{Quantitative evaluation of 3D reconstruction.}}
    \label{tab:geometry}
\end{table}

\subsection{Inverse Rendering and 3D Reconstruction}
\label{sec:comparison}


\paragraph{Inverse rendering.}
We compare Invers3R with single-image methods RGB$\leftrightarrow$X~\cite{zeng2024rgbx} and Marigold-IID~\cite{ke2025marigold}, the fixed-view multi-view method MVInverse~\cite{wu2025mvinverse}, and DiffusionRenderer~\cite{DiffusionRenderer}, which jointly processes video clips with temporal attention. 
For a fair comparison, all methods are initialized from their released checkpoints and fine-tuned on the same training split of our synthetic dataset, then evaluated on the same held-out test subset. 
All methods use the same eight input images at $384{\times}384$ resolution; further training and evaluation details are provided in the supplementary material. Tab.~\ref{tab:pbr} reports errors for albedo, roughness, metallicity, and surface normals. 
Albedo is measured by PSNR, normal is measured by mean angular error, roughness and metallicity are measured by mean absolute error.
Invers3R achieves high accuracy in geometry and reflectance estimation across the entire synthetic dataset.
Fig.~\ref{fig:comparison_synth} shows representative synthetic results, while Fig.~\ref{fig:comparison}(a) shows results on real captures. The results demonstrate that Invers3R reconstructs both reflectance and geometry consistently across views.

\paragraph{3D reconstruction.}
We compare Invers3R with feed-forward 3D reconstruction methods: MUSt3R~\cite{cabon2025must3r}, CUT3R~\cite{wang2025cut3r}, and VGGT~\cite{wang2025vggt}. We fine-tune all methods on the same training split and evaluate them on the same test sequences using identical input views at a resolution of $384 \times 384$. We apply Sim(3) alignment to each sequence before computing the geometry metrics and report accuracy, completeness, and Chamfer distance in meters. Further evaluation details are provided in the supplementary material.
As shown in Table~\ref{tab:geometry}, Invers3R achieves lower errors than MUSt3R, CUT3R and VGGT on all four geometry metrics. Figure~\ref{fig:comparison}(b) shows a real-world scene with strong reflections on a glossy wall. The baselines predict inaccurate depths, while Invers3R recovers better geometry.
Together, these results show that jointly modeling appearance and geometry in the scene memory improves both reflectance estimation and 3D reconstruction.

\begin{figure}



\includegraphics[width=\linewidth]{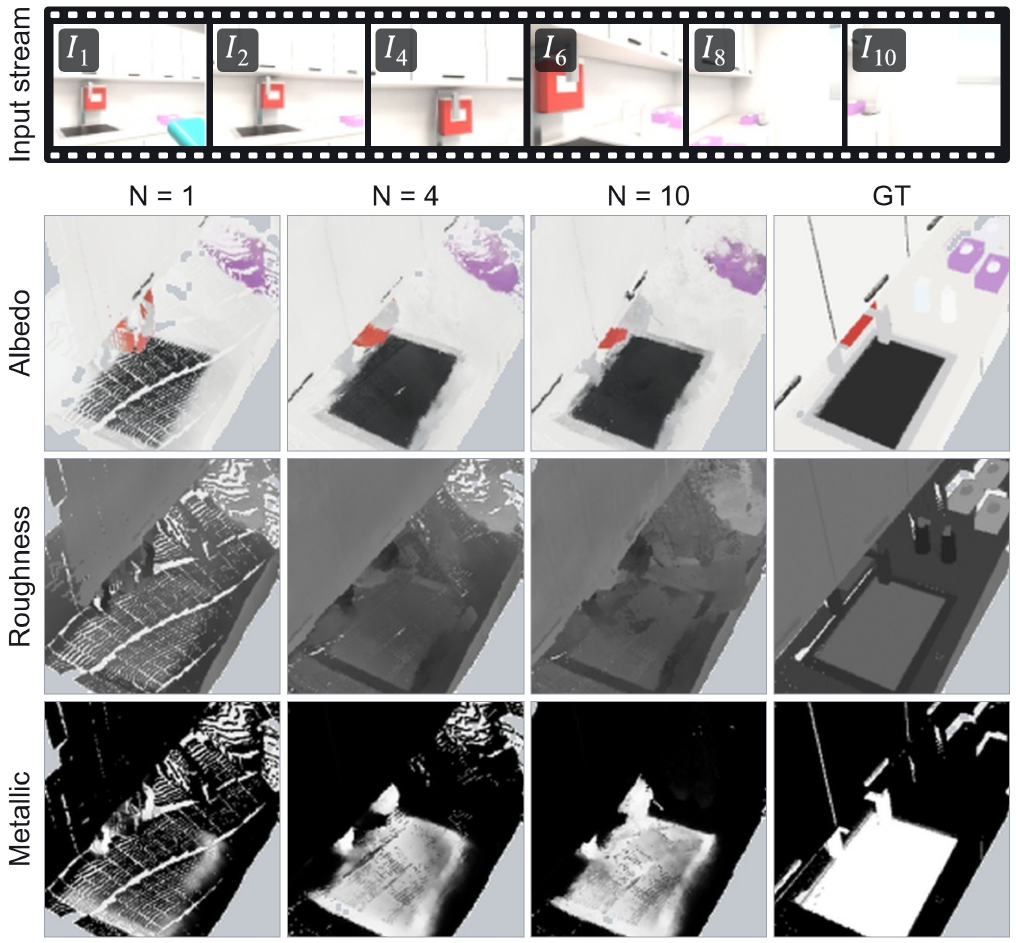}
    \captionof{figure}{\textbf{Streaming update of the 3D PBR map.}
Albedo, roughness, and metallicity are updated as observations accumulate in the scene memory.
}
\label{fig:streaming_pbr}

\setlength{\tabcolsep}{4.0pt}
\footnotesize
\begin{tabular*}{\columnwidth}
{@{\extracolsep{\fill}}l|cccc@{}}
\toprule
 $N$
& Albedo$\uparrow$
& Roughness$\downarrow$
& Metallic$\downarrow$
& Normal$\downarrow$ \\
\midrule


 1   & 16.88 & 0.134 & 0.049 & 11.45 \\
 4   & 17.14 & 0.132 & 0.044 & 11.07 \\
 10  & 17.18 & 0.131 & 0.043 & 10.98 \\
 All & 17.20 & 0.130 & 0.042 & 10.93 \\
\bottomrule
\end{tabular*}
\vspace{-2mm}
\captionof{table}{\textbf{PBR estimation over a stream.}
We evaluate PBR estimation on held-out synthetic walking sequences as additional input views are accumulated in memory.
}
\label{tab:stream_accum}

  \includegraphics[width=\linewidth]{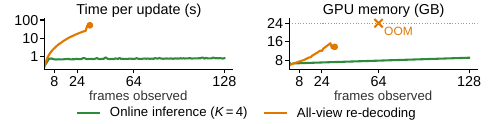}
  \captionof{figure}{
  \textbf{Streaming scalability of Invers3R.}
Online inference with $K=4$ maintains stable update latency and low memory usage up to 128 frames, while full re-decoding runs out of memory.
  }
  \label{fig:stream_scalability}
\end{figure}

\subsection{Streaming Evaluation}

Invers3R maintains a scene-level PBR representation as observations arrive. We evaluate how the reconstruction evolves over a stream and how the computational cost scales with the number of observed frames.

\paragraph{Streaming reconstruction over time.}
Tab.~\ref{tab:stream_accum} reports PBR estimation at different points along held-out synthetic walking sequences. Reconstruction quality generally improves as the stream progresses, and Fig.~\ref{fig:streaming_pbr} shows the corresponding evolution of the scene-level PBR map. This evaluation reflects end-to-end streaming behavior rather than the isolated effect of older observations.

\paragraph{Streaming scalability.}
We evaluate streaming scalability on 128-frame walking sequences from our dataset using an RTX 3090. With $K=4$, online inference maintains nearly constant update latency as the stream grows (Fig.~\ref{fig:stream_scalability}). In contrast, full re-decoding takes more than $50$\,s per update at $N=32$ and runs out of memory at $N=64$. Despite using only the most recent four observations for decoding, $K=4$ preserves PBR accuracy and closely matches $K=8$ at $N=128$ (19.40 vs.\ 19.44\,dB albedo PSNR). Detailed results are provided in the supplementary material.

\begin{figure}[!t]
    \centering

    \includegraphics[width=\linewidth]{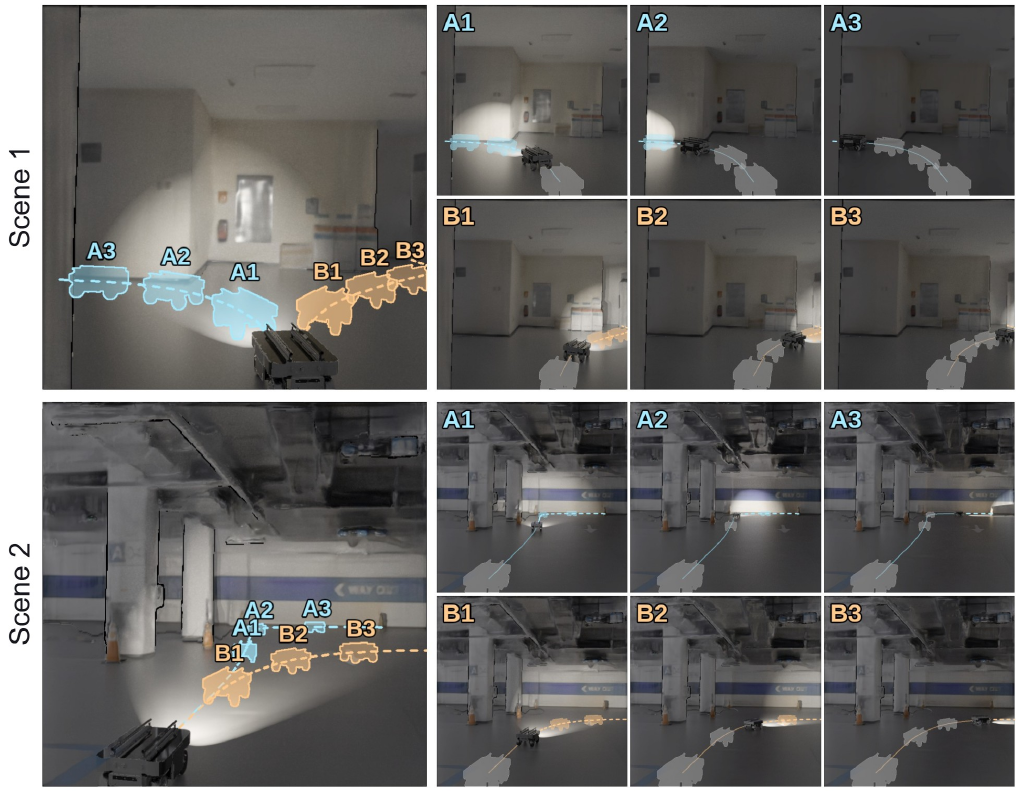}
    \vspace{-6mm}
\caption{\textbf{Future-view relighting on real scenes.}
Starting from the current view we render future views at three waypoints along two candidate paths, A and B, under the robot-mounted light.}
    \label{fig:relight}
\end{figure}

\begin{figure}[!t]
    \centering
    \includegraphics[width=\columnwidth]{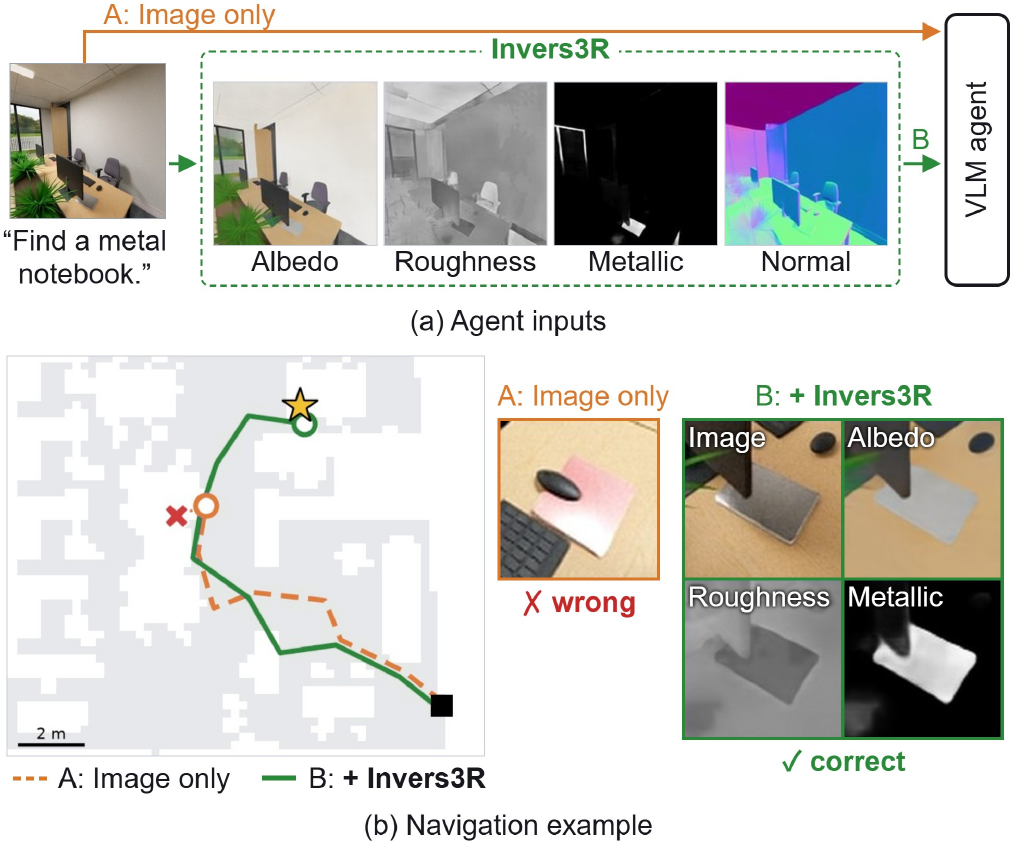}
    \vspace{-6mm}
\caption{\textbf{Material-referred navigation.}
(a) Both agents receive RGB observations, while the Invers3R agent additionally receives the estimated PBR attributes as the stream progresses.
(b) For the given instruction, the RGB-only agent (orange) stops at an incorrect target; the inset shows the object at its stopping position. The Invers3R agent (blue) reaches the correct target (star).
}
    \label{fig:app_vln}

    \vspace{4pt}

\footnotesize
\setlength{\tabcolsep}{4pt}
\begin{tabular*}{\columnwidth}{@{\extracolsep{\fill}}l|ccc@{}}
\toprule
 & Success rate$\uparrow$ & Wrong stop$\downarrow$ & Timeout$\downarrow$ \\
\midrule
RGB only        & 25\% & 62\% & 13\% \\
+ Invers3R      & \textbf{43\%}  & \textbf{45\%} & \textbf{12\%} \\
\bottomrule
\end{tabular*}
 \vspace{-2mm}
\captionof{table}{\textbf{Material-referred navigation accuracy.}
Invers3R improves success rate while reducing wrong stop and timeout.
}
    \label{tab:vln}
     \vspace{-6mm}
\end{figure}

\subsection{Applications of Invers3R}
\label{sec:pbrcloud}

Invers3R updates a PBR pointcloud as observations arrive, reducing the gap between scene acquisition and reconstruction. The resulting material-aware scene representation is therefore available while the scene is still being captured. We demonstrate two applications: future-view relighting and material-referred navigation.

\paragraph{Future-view relighting.}
Streaming inverse rendering can preview future observations along candidate robot trajectories, allowing the robot to assess paths before physically visiting them.
Fig.~\ref{fig:relight} shows two real scenes in which the PBR reconstruction from observations up to the current robot position is used to render two candidate future paths, A and B.
For quantitative evaluation, we use held-out synthetic walks. Each method predicts PBR properties from observations available before a future target view, without using the target image.
At each future camera pose, we compare the rendering with predicted PBR properties against the corresponding rendering with ground-truth PBR properties, excluding regions not observed in the input views. Invers3R achieves $23.68$ dB PSNR, compared with $23.05$ dB for MVInverse.

\vspace{-4mm}

\paragraph{Material-referred navigation.}
Material properties provide cues for navigation when target objects are difficult to distinguish from RGB appearance alone. We evaluate a vision--language navigation agent on four unseen scenes, comparing RGB-only observations with RGB augmented by Invers3R PBR estimates. Across 68 episodes repeated three times, PBR information increases the success rate from $25\%$ to $43\%$ and reduces wrong stops from $62\%$ to $45\%$. A no-memory PBR variant achieves a similar $42\%$ success rate, indicating that the navigation gain in this setting comes primarily from the material cues themselves. Fig.~\ref{fig:app_vln} shows a representative episode in which the RGB-only agent stops at the wrong object, while the PBR-augmented agent reaches the material-referred target.

\subsection{Ablation Study}
\label{sec:ablation}

We ablate the main components of Invers3R. All variants use the same image streams and are retrained from the same initialization with the same training data and schedule. Tab.~\ref{tab:ablation} reports the results.

\paragraph{Memory.}
For \emph{w/o fusion into memory}, we disable appearance-feature fusion
into the memory input while retaining the appearance feature paths
used by the PBR head. 
For \textit{w/o entire memory}, we remove the multi-layer memory and process each frame independently. Both variants degrade PBR and geometry estimation, with removing the entire memory causing the largest increase in depth error.

\paragraph{Encoders and feature path.}
We ablate each encoder individually to assess the contribution of the geometry, semantic, and multi-scale feature streams. Removing any of them degrades performance. We also evaluate \textit{w/o ResNeXt bypass}, which removes the direct multi-scale feature path to the PBR head while preserving the corresponding features in memory. This shows that both memory-accumulated features and the bypass contribute to PBR estimation.

\begin{table}[t]
\footnotesize
\centering
\setlength{\tabcolsep}{1.5pt}
\renewcommand{\arraystretch}{1.04}
\begin{tabular}{@{}l@{\hspace{2.5pt}}|ccccc@{}}
\toprule

& Albedo$\uparrow$
& Roughness$\downarrow$
& Metallic$\downarrow$
& Normal$\downarrow$
& Depth$\downarrow$ \\
\midrule

Full model
& \textbf{18.78} & \textbf{0.137} & \textbf{0.044} & \textbf{10.91} & \textbf{0.074} \\
\midrule

w/o fusion into memory
& 18.26 & 0.146 & 0.049 & 11.53 & 0.106 \\
w/o entire memory
& 18.05 & 0.141 & 0.047 & 11.54 & 0.124 \\
\midrule
w/o MUSt3R encoder
& 18.51 & 0.140 & 0.050 & 11.46 & 0.089 \\

w/o DINOv3 encoder & 18.29 &	0.157	&0.046	&13.29	&0.097 \\
w/o ResNeXt encoder
& 17.85 & 0.144 & 0.052 & 11.63 & 0.079 \\
w/o ResNeXt bypass
& 18.03 & 0.144 & 0.047 & 11.58 & 0.076 \\

\bottomrule
\end{tabular}
\caption{\textbf{Ablation of Invers3R.}
}
\label{tab:ablation}
\vspace{-2mm}
\end{table}

\begin{figure}
    \setlength{\tabcolsep}{3.0pt}
    \footnotesize
    \centering
    \vspace{-2mm}
    \includegraphics[width=\columnwidth]{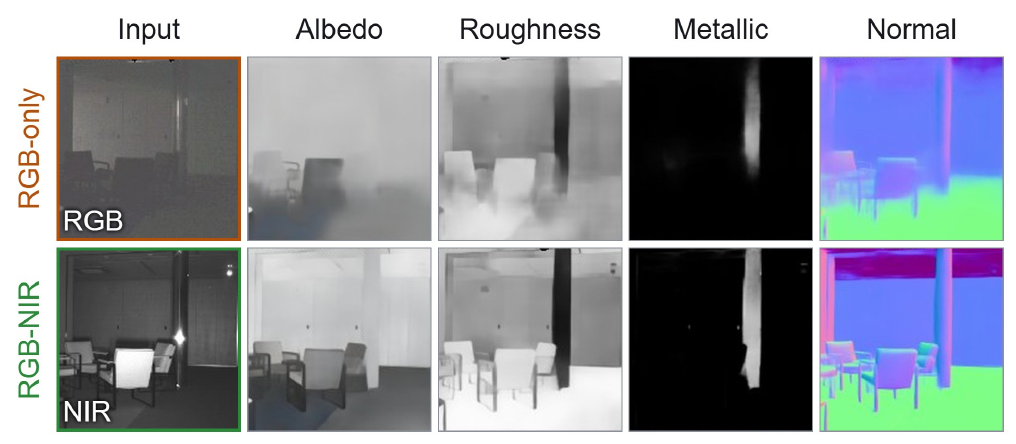}
    \vspace{-6mm}
    \caption{\textbf{Effect of the RGB--NIR extension.} Using active NIR light source improves PBR paramter estimation.
    }
    \label{fig:rgb_vs_nir}
     \centering
    \footnotesize
    \begin{tabular}{l|l|cccc}
\toprule
 & Input & Albedo$\uparrow$ & Roughness$\downarrow$ & Metallic$\downarrow$ & Normal$\downarrow$  \\
\midrule
\multirow{2}{*}{Test set} & RGB      & 18.78 & 0.137 & 0.044 & 10.91 \\
                        & RGB--NIR & \textbf{19.00} & \textbf{0.132} & \textbf{0.042} & \textbf{9.08}  \\
\midrule
\multirow{2}{*}{Dark subset}   & RGB      & 18.11 & 0.155 & 0.045 & 13.55 \\
                        & RGB--NIR & \textbf{18.64} & \textbf{0.144} & \textbf{0.041} & \textbf{10.45} \\
\bottomrule
\end{tabular}
   \vspace{-2mm}
    \captionof{table}{\textbf{Effect of the NIR flash.}  NIR flash improves PBR parameter estimation in both settings, especially under dark ambient.
    }
    \vspace{-4mm}
    \label{tab:nir_dark}
\end{figure}

\subsection{Effect of the NIR Flash}
\label{sec:nir_results}

The RGB--NIR extension receives a pixel-aligned NIR image illuminated by a flash co-located with the camera, in addition to the RGB input. We co-render this signal for the synthetic data and use real RGB--NIR sequences~\cite{kim2025pixel}. We train the RGB--NIR extension on the same training set augmented with paired NIR flash images, using the same supervision as the RGB-only model.
For InteriorVerse, we render approximate NIR flash images using the ground-truth depth and PBR parameters.
Fig.~\ref{fig:rgb_vs_nir} shows the effect on real sequences. The active NIR image provides additional appearance cues under weak ambient illumination.
Tab.~\ref{tab:nir_dark} demonstrates that
on the dark subset, the RGB--NIR extension reduces mean normal error
from $13.55^\circ$ to $10.45^\circ$.
\section{Conclusion}
\label{sec:conclusion}

We presented Invers3R, a feed-forward method for scene-scale streaming
inverse rendering from unposed image streams. It incorporates appearance
features into a multi-layer scene memory and predicts geometry and PBR
attributes as new images arrive. The resulting pointcloud remains available
during acquisition and supports future-view relighting and material-referred
navigation. The RGB--NIR extension further improves PBR estimation.
\vspace{-2mm}
\paragraph{Limitations.}
Although our synthetic scenes are guided by real-world captures, Invers3R is trained with synthetic material supervision and does not fully capture real-world reflectance. Future work could incorporate real material measurements and BRDF fitting for more accurate supervision. 
Invers3R assumes opaque surfaces and does not model transmission
or refraction. It does not estimate illumination;
relighting therefore requires externally specified lighting.

\section*{LLM Usage Statement.}
We used Claude (Anthropic), ChatGPT (OpenAI), and Codex (OpenAI) in this work. \textbf{Code and experiments:} Claude and Codex assisted in writing training and evaluation code and in managing experiments, including launching runs and tracking results. \textbf{Data:} Claude and Codex assisted in planning the placement of 3D assets in synthetic scenes, modeling scenes from multi-view photographs of real interiors, and checking rendered images for realism. \textbf{Figures:} Claude and ChatGPT assisted with figure layout and presentation; no generated images or illustrations are included, and all images, renderings, and numbers shown come from our data and experiments. \textbf{Writing:} Claude and ChatGPT were used for drafting, editing, and literature search. The authors reviewed and revised all generated content, verified all technical claims and experimental results, and take full responsibility for the paper.

{
    \small
    \bibliographystyle{ieeenat_fullname}
    \bibliography{references}
}


\end{document}


\maketitlesupplementary
\appendix

{\setcounter{tocdepth}{1}\small\tableofcontents}
\vspace{4pt}

\section{Additional qualitative results}
\label{sec:supp_qual}
\begin{figure*}[t]
  \centering
  \includegraphics[width=\textwidth]{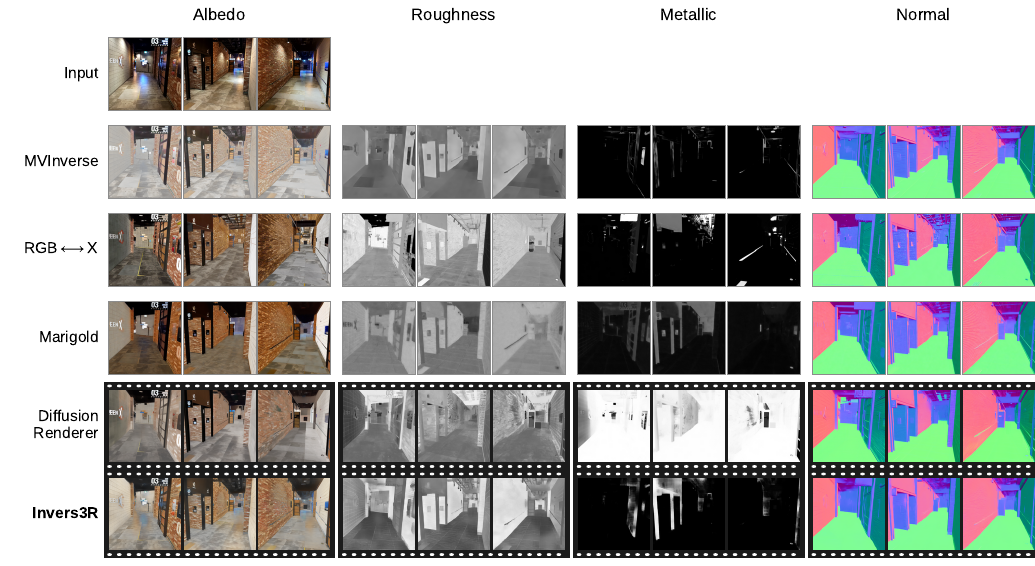}
  \caption{\textbf{Real-data PBR comparison} on an indoor brick corridor captured with a phone (three views). Methods that process the input as a video (DiffusionRenderer, Invers3R) are shown on a film strip. All baselines are fine-tuned; Invers3R uses all-view
  decoding.
  No ground truth is available for real captures.}
  \label{fig:supp_real_pbr}
\end{figure*}

\begin{figure*}[t]
  \centering
  \includegraphics[width=\textwidth]{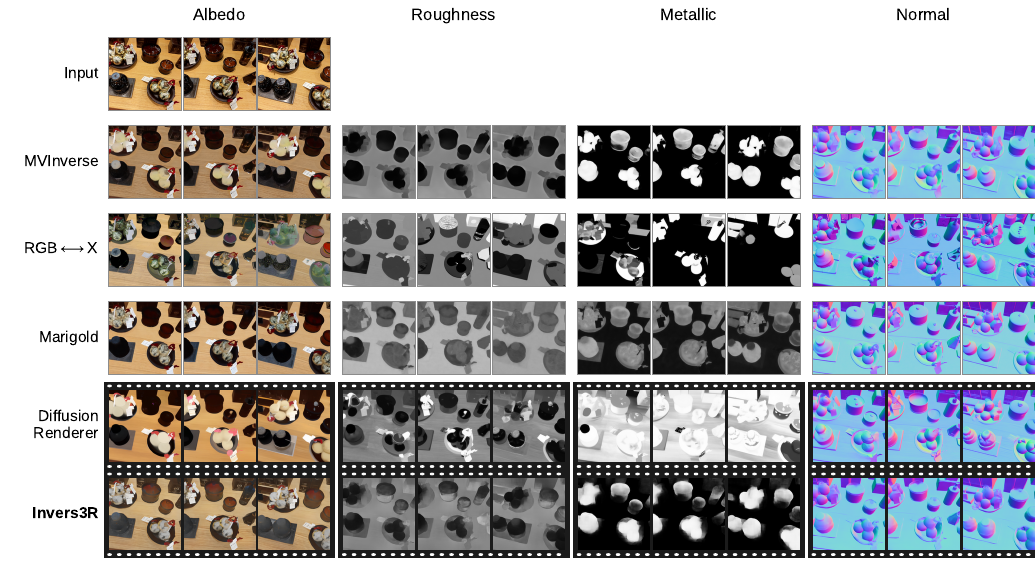}
  \caption{\textbf{Real capture with metal objects} (16 phone views, three shown). Invers3R recovers the metallicity and gold
  albedo of the wire ornaments, whereas MVInverse and DiffusionRenderer wash them out to cream. Both Invers3R and
  MVInverse falsely flag the dark glazed jars as metallic. All baselines are fine-tuned; Invers3R uses all-view decoding of
  the 16 views.}
  \label{fig:supp_real_metal}
\end{figure*}

\begin{figure*}[t]
  \centering
  \includegraphics[width=\textwidth]{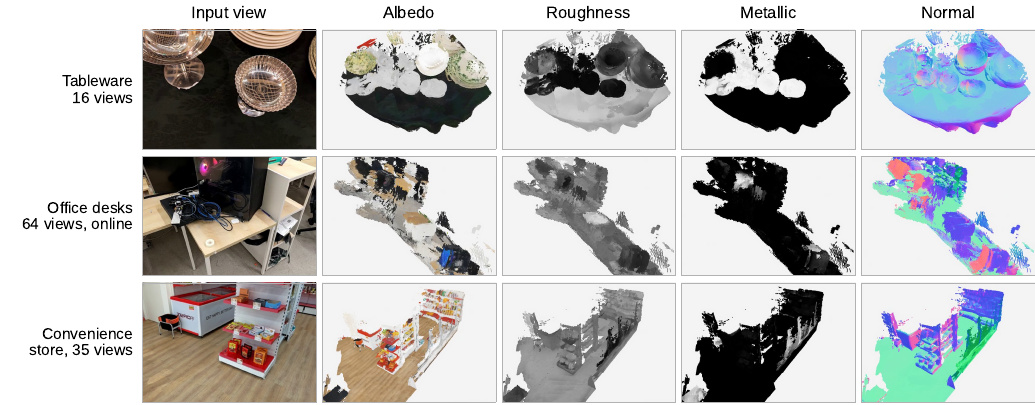}
  \caption{\textbf{PBR point clouds of real phone captures.} Each point carries the predicted albedo, roughness, metallicity
  and normal. Tableware and convenience store: all-view decoding; office desks: online inference.}
  \label{fig:supp_pointclouds}
\end{figure*}

\Cref{fig:supp_real_pbr} repeats the real-data comparison of the main paper (Fig.~5a) with all fine-tuned
PBR baselines on another phone capture, and \cref{fig:supp_real_metal} adds a real scene with metal objects,
including a failure case. \Cref{fig:supp_pointclouds} shows the PBR point clouds of three real captures from the
supplementary video.

\section{Applications}
\label{sec:supp_apps}
The PBR point cloud of Invers3R supports uses that a geometry-only or RGB-only reconstruction cannot.
We demonstrate three applications: future-view relighting (\cref{sec:supp_relight}), material-aware navigation
(\cref{sec:supp_nav}) and 3D metal search (\cref{sec:supp_metal}); the first two appear in the supplementary video.

\subsection{Future-view relighting}
\label{sec:supp_relight}
\begin{figure*}[t]
  \centering
  \includegraphics[width=\textwidth]{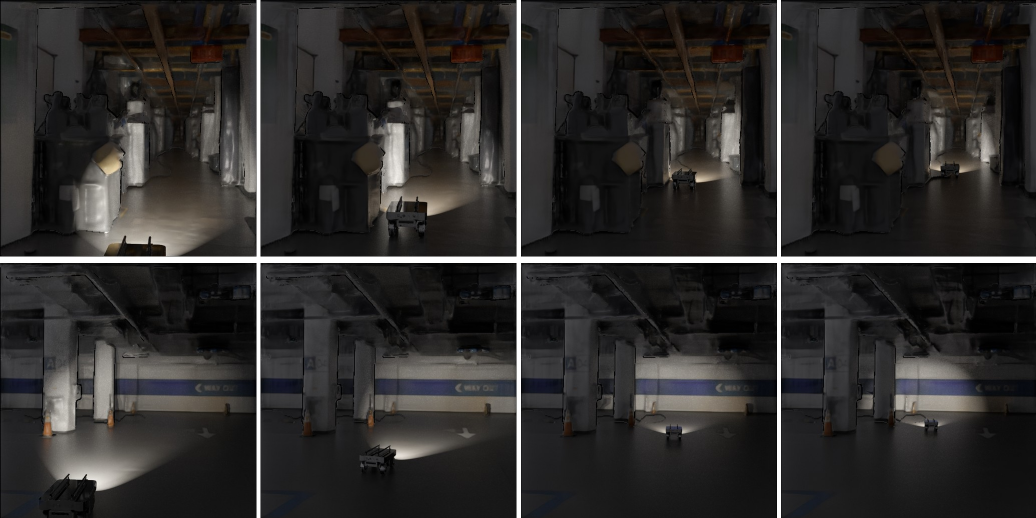}
  \caption{\textbf{Future-view relighting.} A robot with headlights placed in the Invers3R reconstruction of a real
  corridor (top) and a parking garage (bottom), shown at its future positions $t+1$, $t+2$, $t+3$, \dots\ from left to
  right. The scene is shaded with the predicted PBR maps.}
  \label{fig:supp_relight}
\end{figure*}

Future-view relighting predicts how a robot's own lights will change the appearance of the region observed so far,
along a path it may take next. We place an AgileX Ranger Mini robot with two headlights in the Invers3R reconstruction
of a real capture and render the scene with the predicted albedo, normal, roughness and metallicity under the
headlights. \Cref{fig:supp_relight} shows the relit scene with the robot at its positions at $t+1$, $t+2$, $t+3,\dots$

\paragraph{Path-traced relighting of a real capture.} Per-pixel shading, as in the benchmark below, cannot cast shadows, bounce light or
insert new objects such as the robot. Because Invers3R reconstructs geometry and materials in 3D, we can instead
treat the reconstruction as an ordinary 3D scene and path-trace it. The predicted points of the observed frames form a
triangle mesh whose vertices carry the predicted normal, albedo, roughness and metallicity (principled BSDF). A textured
robot model with two headlights ($28^\circ$ spot lights, warm white) moves along the path. Each frame is path-traced
with Mitsuba~3~\cite{jakob2022mitsuba3} (up to 6 bounces), so the headlights cast shadows, glossy and metallic surfaces
show moving highlights, and light bounces between surfaces. The mesh is coarser than the image, so we divide the
rendered colour by the rendered albedo and multiply it by the pixel-aligned predicted albedo: fine texture comes from
the predicted maps, and the mesh only shapes the light.

\paragraph{Benchmark scene.} At step $t$ the scene is built from frames $0,\dots,t-1$ only. We build a range-image mesh per frame at
stride 2 and drop triangles spanning depth discontinuities (longest edge $>6\times$ the shortest or $>10\times$ the
median). All per-frame meshes are then concatenated without merging or confidence filtering. Geometry is either the
method's own or the ground truth. Own geometry uses Invers3R's global pointmaps, aligned to the ground truth with one
similarity transform; ground-truth depth and poses place every method's maps on the same surface.

\paragraph{Benchmark shading.} For the quantitative comparison below, a simpler renderer keeps every method on
equal terms: diffuse $\mathbf{A}(1-\mu)/\pi$ plus GGX specular with Smith--Schlick masking and Schlick Fresnel,
$F_0=0.04(1-\mu)+\mu\mathbf{A}$, roughness clipped at $0.05$. The two headlights are warm-white spot lights $\pm0.13$\,m
apart, $0.12$\,m above the floor and $0.37$\,m ahead of the robot base. Each has a $28^\circ$ half-angle with a soft
edge from $0.55\times$ the angle, is tilted $4^\circ$ down and falls off with the inverse square of distance. We
estimate the floor height from the up-facing points and add a dim ambient term ($0.006\times$ albedo). A z-buffer
resolves visibility: there are no shadows or interreflections, and pixels not covered by the reconstruction stay empty.

\paragraph{Evaluation.} We evaluate the relit view at the future camera $t-1+k$ against a reference shaded from its
ground-truth maps and depth. One exposure per sample maps the 98th percentile of the reference luminance to $0.8$. We
compute PSNR, SSIM and LPIPS on pixels that are valid in the ground truth and covered by the reconstruction, skip
samples with fewer than 200 such pixels, and average over samples.
We use five synthetic walking sequences of 24 frames (a warehouse, a lounge, an apartment, a parking lobby and a store,
$384$\,px), $t\in\{4,8,16\}$ and $k\in\{1,2,4\}$, which gives 44 samples (one has too few covered pixels). Invers3R uses
all-view decoding of frames $0,\dots,t-1$; the baselines are the fine-tuned models of \cref{sec:supp_baselines}, run on the
same frames. The PBR baselines predict per-view maps without geometry, so every method's maps are placed on the
ground-truth geometry, and the comparison isolates the material and normal estimates (\cref{tab:supp_relight}).
Invers3R has the highest PSNR ($+0.63$\,dB over MVInverse), but MVInverse is better in SSIM and LPIPS. With its own
geometry instead of the ground truth, Invers3R covers more of the target view and reaches $20.64$\,dB, which measures the
full pipeline.

\begin{table}[t]
\centering\footnotesize
\setlength{\tabcolsep}{3pt}
\begin{tabular}{@{}l l cccc@{}}
\toprule
Maps & Geometry & Cov. & PSNR$\uparrow$ & SSIM$\uparrow$ & LPIPS$\downarrow$\\
\midrule
MVInverse & GT & 0.81 & 23.05 & \textbf{0.660} & \textbf{0.447}\\
Marigold-IID & GT & 0.81 & 22.92 & 0.552 & 0.517\\
RGB$\leftrightarrow$X & GT & 0.81 & 20.92 & 0.463 & 0.577\\
Invers3R & GT & 0.81 & \textbf{23.68} & 0.645 & 0.472\\
\midrule
Invers3R & own & 0.86 & 20.64 & 0.620 & 0.519\\
\midrule
GT maps of frames $0..t{-}1$ & GT & 0.81 & 29.47 & 0.783 & 0.369\\
\bottomrule
\end{tabular}
\caption{\textbf{Future-view relighting} (44 samples). Baselines are fine-tuned on our data. Cov.: share of the target
view covered by the reconstruction.
The last row is the ceiling given by the ground-truth maps of the observed frames.}
\label{tab:supp_relight}
\end{table}

\subsection{Material-aware navigation}
\label{sec:supp_nav}
We test whether material estimates made online help a vision-language agent find an object described by its
appearance. This is a small study of the usefulness of online material cues; it does not isolate the effect of the
memory.

\paragraph{Task.} The agent receives a one-line instruction such as ``Find a black coffee cup.'' in one of four
synthetic scenes of our dataset (an office, a two-storey house, a courtyard house and an outdoor plaza). Any instance of the named category with the named attribute is a goal; the other instances of that
category differ clearly in the attribute (colour $\Delta E\ge15$, roughness by $\ge0.15$ or metallicity by $\ge0.5$).
There are 34 instructions (27 on colour, 5 on finish, 2 on metal) with two start points
each, $4$--$12$\,m from the nearest goal view, giving 68 episodes.

\paragraph{Agent and input.} The agent is Claude Sonnet~5.5 (\texttt{claude-sonnet-5-5}, low reasoning effort, default
temperature) with a fixed system prompt: it controls a robot looking for one object, either moves to a listed
neighbouring waypoint or stops and names an object, and fails if it stops on the wrong object or runs out of its
20 steps.

\emph{Common input.} All conditions use the same observation interface: at each step the agent receives the 8 views
at its waypoint ($224$\,px, headings $0^\circ$--$315^\circ$), together with the neighbouring waypoints, its visit history, its
previous note and an object map. The object map lists every instance of the goal category seen so far, with its
distance and heading; object segmentation, positions and visibility come from ground truth in all
conditions.

\emph{Material input.} The conditions differ only in what is added to each object-map entry:
\begin{itemize}
  \item \emph{RGB only}: nothing; the baseline without material information.
  \item \emph{PBR, no memory}: a text summary of the PBR maps predicted by an Invers3R model trained and run on single
  frames.
  \item \emph{PBR, memory}: the same summary from the matched streaming Invers3R model.
\end{itemize}

\needspace{4\baselineskip}\noindent
The summary gives the object's predicted albedo colour, roughness and metallicity as words and values (\eg colour name,
finish, metal or non-metal). It is the median over the object's pixels in the 8 views of every waypoint of the scene,
computed once per scene before the episodes, so it does not depend on the agent's path or on which views it has
observed so far; the agent does not see the PBR maps as images. The two PBR conditions use the same summary and the same aggregation, so they differ only in the model
that predicts the maps.

\paragraph{Scoring.} An episode is a \emph{success} if the agent stops on a goal and a \emph{wrong stop} if it stops on
another object. All other episodes are counted as a \emph{timeout} (as in the main paper): the agent ran out of steps, or stopped without a
valid object. SPL weights success by the ratio of the shortest to the travelled path. Each condition was run three
times on the 68 episodes (204 runs); runs differ only by sampling.

\begin{table}[t]
\centering\footnotesize
\setlength{\tabcolsep}{3pt}
\begin{tabularx}{\linewidth}{@{}>{\raggedright\arraybackslash}X cccc c@{}}
\toprule
Object-map text & SR & SPL & Wrong & Timeout & SR per run\\
\midrule
RGB only & 25.5 & 12.8 & 61.8 & 12.7 & 25.0 / 27.9 / 23.5\\
PBR, no memory & 42.2 & 19.2 & 44.1 & 13.7 & 41.2 / 44.1 / 41.2\\
PBR, memory & 43.1 & 21.3 & 45.1 & 11.8 & 42.6 / 44.1 / 42.6\\
\bottomrule
\end{tabularx}
\caption{\textbf{Material-aware navigation} (\%, 68 episodes $\times$ 3 runs). SR: success rate; SPL: success
weighted by path length; wrong: stopped on a non-goal object; timeout: ran out of steps or stopped without a valid object.}
\label{tab:supp_nav}
\end{table}

\begin{figure}[t]
  \centering
  \includegraphics[width=\linewidth]{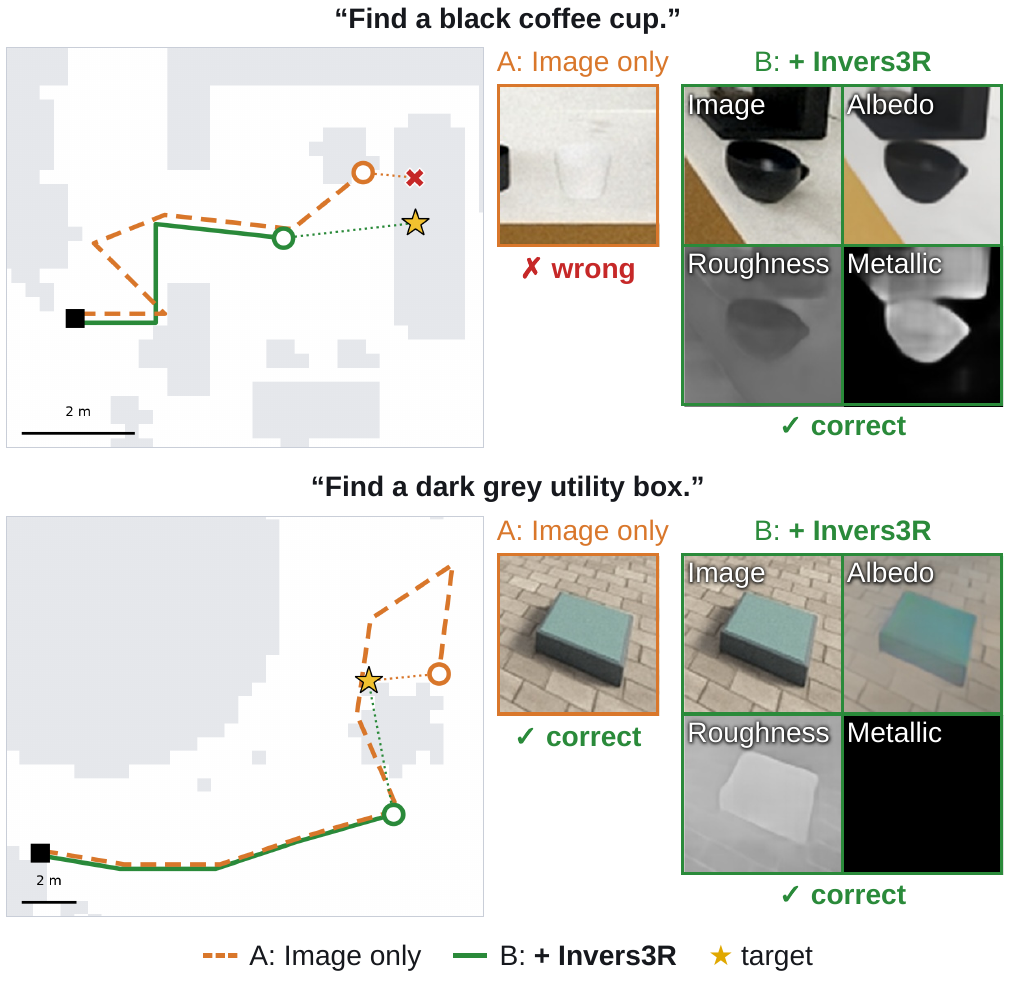}
  \caption{\textbf{Navigation examples.} Paths of agent A (RGB only) and agent B (+ Invers3R material) on the
  top-down map, the object each agent stops at, and B's Invers3R maps of that object.
  }
  \label{fig:supp_nav}
\end{figure}

\Cref{tab:supp_nav} lists the results. Providing Invers3R material estimates raises the success rate from $25.5\%$ to $42$--$43\%$
(no memory against RGB only: $+16.7$ points, $95\%$ interval $[+6.9,+27.5]$ over questions). The gain comes mostly from fewer wrong stops and mainly from colour questions. The two
PBR conditions are within noise of each other ($+1.0$ points, $[-5.4,+7.4]$), so this study shows that online material
cues help the agent, not that the memory does. \Cref{fig:supp_nav} shows two episodes.

\subsection{Metal search}
\label{sec:supp_metal}
\begin{figure}[t]
  \centering
  \includegraphics[width=\linewidth]{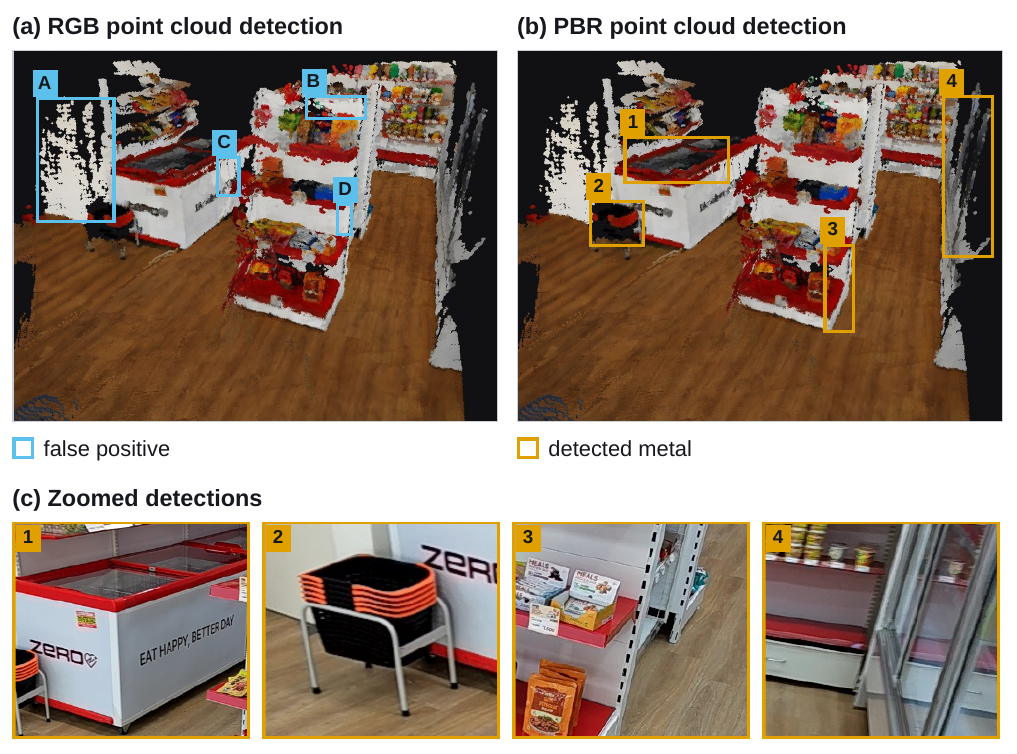}
  \caption{\textbf{Metal search.} (a) RGB point cloud, (b) Invers3R PBR point cloud; false positives in blue,
  detected metal in orange, (c) zoomed detections.}
  \label{fig:supp_metal_store}
\end{figure}

The metallic map makes metal parts of a scene searchable in 3D. We search the reconstructed point cloud of a real
convenience store (\cref{fig:supp_metal_store}) once on the RGB point cloud and once on the PBR point cloud of
Invers3R. On the RGB point cloud, bright or specular-looking regions such as ceiling lights and white panels are
returned as false positives; on the PBR point cloud, the returned regions are metal objects such as a chest freezer
and wire baskets.

\section{Network architecture}
\label{sec:supp_arch}
\subsection{Encoders and $\textsc{Fuse}$}
\label{sec:supp_fuse}
\begin{figure}[t]
  \centering
  \includegraphics[width=\linewidth]{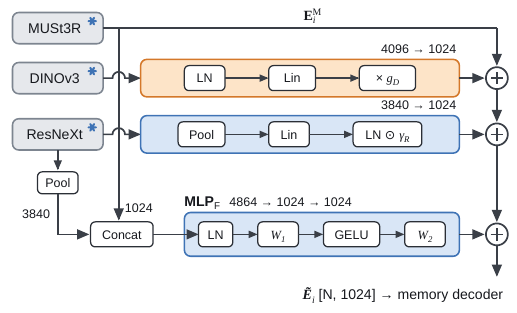}
  \caption{\textbf{$\textsc{Fuse}$.} In this figure, grey marks pretrained, frozen modules, blue modules
  learned in earlier stages and frozen in the final stage, and orange modules trained in the final stage.}
  \label{fig:supp_arch_fuse}
\end{figure}

$\textsc{Fuse}$ (Eq.~(3) of the main paper, \cref{fig:supp_arch_fuse}) adds the encoder outputs to the MUSt3R token as residual terms, so
the fused token $\Et_i$ keeps the $1024$-d shape the decoder was trained on.

\paragraph{Encoders.}
All encoders are frozen and taken from the official releases.
{\raggedright
\begin{itemize}
  \item $\E^{\mathrm{M}}_i$: MUSt3R ViT-L/16 encoder~\cite{cabon2025must3r}, checkpoint \texttt{MUSt3R\_224\_cvpr}.
  \item $\E^{\mathrm{D}}_i$ (main-paper Eq.~(1)): DINOv3 ViT-L/16~\cite{simeoni2025dinov3}, checkpoint
  \texttt{dinov3-vitl16-pretrain-lvd1689m}.
  \item $\E^{\mathrm{R}}_i$: ResNeXt-101 32$\times$8d~\cite{Xie2016resnext}, WSL checkpoint \texttt{resnext101\_32x8d\_wsl}.
\end{itemize}\par}

\paragraph{Fused token.}
From DINOv3 we take layers 5, 11, 17 and 23, each with the final norm, and concatenate them into a $4096$-d token.
From ResNeXt we keep the outputs of its four stages ($256, 512, 1024, 2048$ channels at strides $4, 8, 16, 32$); this
pyramid is pooled into the fused token and also feeds the PBR-head bypass (\cref{sec:supp_pbr}).
\emph{Resampling.} All sizes are for a $384$\,px input ($24\times24$ tokens on a $16$\,px grid). For a $384$\,px image, DINOv3 runs on a $448$\,px upsampled input ($28\times28$ tokens), which is
resized bilinearly to the $24\times24$ token grid; the ResNeXt maps are adaptive-average-pooled to the same grid.
The fused token is
\begin{equation}
\begin{aligned}
\Et_i \;=\; \E^{\mathrm{M}}_i
 &+ g_{\mathrm{D}}\,\Lin\!\big(\LN\,\E^{\mathrm{D}}_i\big)\\
 &+ \boldsymbol{\gamma}_{\mathrm{R}}\odot\LN\,\Lin\!\big(\Pool(\E^{\mathrm{R}}_i)\big)\\
 &+ \MLP_{\mathrm{F}}\!\big([\E^{\mathrm{M}}_i;\Pool(\E^{\mathrm{R}}_i)]\big).
\end{aligned}
\label{eq:supp_fuse}
\end{equation}
\begin{itemize}
  \item \emph{DINOv3 term.} The $4096$-d DINOv3 token is projected to $1024$-d by LayerNorm and a
  zero-initialised linear layer and scaled by a fixed scalar gain $g_{\mathrm{D}}=1.92$.
  \item \emph{ResNeXt term.} The four pyramid levels are pooled to the token grid and
  concatenated ($3840$ channels), mapped to $1024$-d by a linear layer with LayerNorm, and scaled per channel by a
  zero-initialised gate $\boldsymbol{\gamma}_{\mathrm{R}}\in\mathbb{R}^{1024}$.
  \item \emph{Fusion MLP.} $\MLP_{\mathrm{F}}(\mathbf{z})=W_2\,\mathrm{GELU}(W_1\,\LN(\mathbf{z}))$ with
  $W_1\in\mathbb{R}^{1024\times4864}$ and $W_2\in\mathbb{R}^{1024\times1024}$, applied to the MUSt3R token and the pooled
  pyramid ($1024+3840=4864$ channels). $W_2$ is initialised at $0.3\times$ the default weights with a zero bias.
\end{itemize}
All terms act per token. The ResNeXt term and $\MLP_{\mathrm{F}}$ were learned in earlier training stages and are
frozen in the final stage; the DINOv3 term is trained in the final stage.

\subsection{Multi-layer memory decoder}
\label{sec:supp_memory}
\begin{figure}[t]
  \centering
  \includegraphics[width=\linewidth]{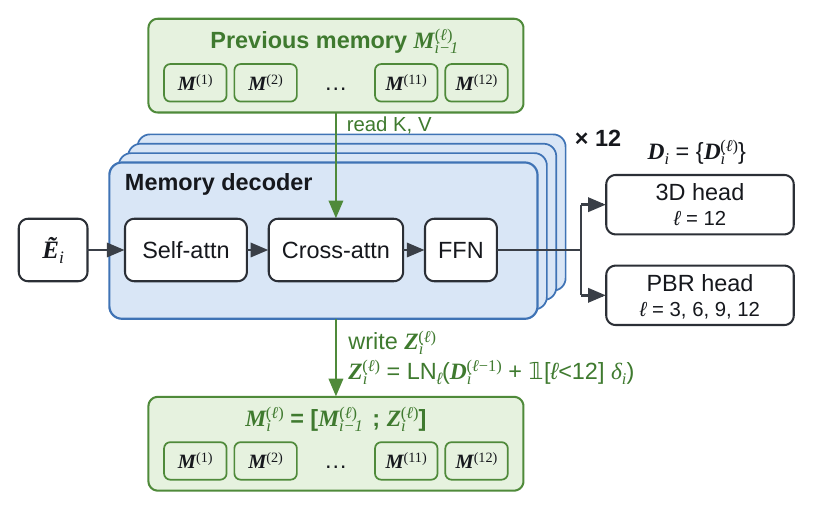}
  \caption{\textbf{Multi-layer memory decoder.} Colours group modules and do not mark the training stage. Each of the 12 decoder layers $\ell$ runs
  self-attention within frame $i$, cross-attention to that layer's memory $\M^{(\ell)}_{i-1}$ (keys and values from all
  previous frames), and an FFN. The layer states of frame $i$ are then written to the memory, giving $\M_i$. The
  decoder output $\D_i$ feeds the 3D and PBR heads.}
  \label{fig:supp_arch_dec}
\end{figure}

The decoder of Eq.~(4) of the main paper follows MUSt3R~\cite{cabon2025must3r} without architectural change
(\cref{fig:supp_arch_dec}). A linear layer maps the fused token $\Et_i$ to the decoder width ($768$), and 12
transformer blocks follow. In block $\ell$ the tokens of frame $i$ attend to each other and cross-attend to the memory
$\M^{(\ell)}_{i-1}$ of that block, which holds every earlier frame. The decoder computes the layer states
$\D_i=\{\D^{(\ell)}_i\}_{\ell=1}^{12}$ and updates the layer-wise memory, giving $\M_i$. Because the decoder input is the fused token, the
appearance features of $\E^{\mathrm{D}}$ and $\E^{\mathrm{R}}$ are written into the memory together with the
geometry features of $\E^{\mathrm{M}}$, and later frames can read them.

The main paper writes the memory update as $[\M_{i-1};\D_i]$; concretely, as in MUSt3R, the stored tensor
$\mathbf{Z}^{(\ell)}_i$ is the input of each block plus a feedback term from block 11:
\begin{equation}
\begin{aligned}
\boldsymbol{\delta}_i&=\MLP_{\mathrm{fb}}(\LN\,\D^{(11)}_i),\\
\mathbf{Z}^{(\ell)}_i&=\LN_\ell\big(\D^{(\ell-1)}_i+\mathbb{1}[\ell<12]\,\boldsymbol{\delta}_i\big),\\
\M^{(\ell)}_i&=\big[\M^{(\ell)}_{i-1};\mathbf{Z}^{(\ell)}_i\big].
\end{aligned}
\label{eq:supp_memwrite}
\end{equation} The memory is never truncated. The decoder was initialised from MUSt3R and
is trained together with the 3D head and the PBR head.

\subsection{PBR head}
\label{sec:supp_pbr}
\begin{figure}[t]
  \centering
  \includegraphics[width=\linewidth]{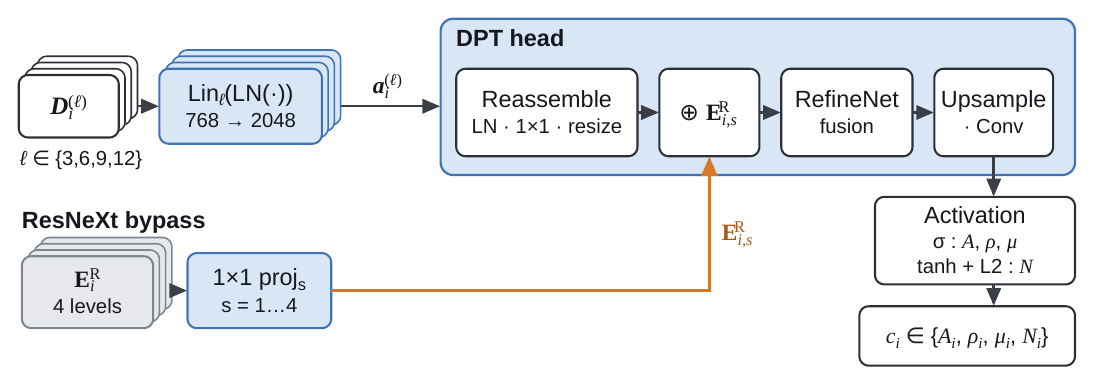}
  \caption{\textbf{PBR head.} Colours group modules and do not mark the training stage. $\textsc{Head}^{\mathrm{PBR}}$ samples the memory decoder output $\D_i$ at
  blocks $\ell\in\{3,6,9,12\}$. Adapters $\mathrm{Lin}_\ell(\LN(\cdot))$ map each layer to $2048$-d tokens $\mathbf{a}^{(\ell)}_i$
  of four DPT heads, one per map $c\in\{\mathbf{A},\boldsymbol{\rho},\boldsymbol{\mu},\mathbf{N}\}$. The ResNeXt
  features bypass the decoder and enter each DPT head at the matching level $s$; the activation layer is
  $\sigma$ for $\mathbf{A},\boldsymbol{\rho},\boldsymbol{\mu}$ and $\tanh$ with normalisation for $\mathbf{N}$.}
  \label{fig:supp_arch_pbr}
\end{figure}

The PBR head follows the DPT heads of MVInverse~\cite{wu2025mvinverse}: one DPT head~\cite{ranftl2021dpt} per map
$c\in\{\mathbf{A},\boldsymbol{\rho},\boldsymbol{\mu},\mathbf{N}\}$. In MVInverse only the albedo head has a ResNeXt
bypass, which adds level $s\in\{1,\dots,4\}$ of $\E^{\mathrm{R}}_i$ (stride $4,\dots,32$) to DPT level $s$ through a
$1{\times}1$ projection. We give the roughness, metallicity and normal heads the same bypass, with zero-initialised
projections; this is the skip path of Eq.~(6) of the main paper, ablated in Sec.~5 of the main paper. A DPT head reads four transformer
layers, so we take the decoder outputs $\D_i$ at layers $\ell\in\{3,6,9,12\}$ and map each to the $2048$-d tokens
$\mathbf{a}^{(\ell)}_i$ the MVInverse heads were built for; the four DPT heads read these tokens together with the
ResNeXt pyramid (\cref{fig:supp_arch_pbr}):
\begin{align}
\mathbf{a}^{(\ell)}_i&=\mathrm{Lin}_\ell\big(\LN(\D^{(\ell)}_i)\big),\qquad \ell\in\{3,6,9,12\},
\label{eq:supp_tokens}\\
c_i&=\mathrm{DPT}_c\big(\mathbf{a}^{(3)}_i,\mathbf{a}^{(6)}_i,\mathbf{a}^{(9)}_i,\mathbf{a}^{(12)}_i;\,\E^{\mathrm{R}}_i\big),
\label{eq:supp_pbrhead}
\end{align}
for each map $c\in\{\mathbf{A},\boldsymbol{\rho},\boldsymbol{\mu},\mathbf{N}\}$. Together,
\cref{eq:supp_tokens,eq:supp_pbrhead} form $\textsc{Head}^{\mathrm{PBR}}(\D_i,\E^{\mathrm{R}}_i)$.
The adapters $\mathrm{Lin}_\ell$ ($768\to2048$) are shared by the four maps. The output activation is a sigmoid for
$\mathbf{A}$, $\boldsymbol{\rho}$ and $\boldsymbol{\mu}$ (albedo is predicted in sRGB and converted to linear), and
$\tanh$ followed by $L_2$ normalisation for $\mathbf{N}$, in the camera frame of view $i$.

\paragraph{Online mode.}
In online mode each new frame $i$ is encoded once and decoded once against $\M_{i-1}$, which holds every earlier frame,
and its entries $\mathbf{Z}^{(\ell)}_i$ are appended (\cref{eq:supp_memwrite}); earlier frames ($j<i$) are never
re-decoded, and each frame's output is finalised at its arrival step. With a memory window $K$, every decoder
block attends only to the memory entries of the $K$ most recent frames, $\M^{(\ell)}_{i-1}[i-K,\dots,i-1]$, instead of the
full memory; $K=\mathrm{all}$ keeps every earlier frame. Both heads use the current frame's memory-conditioned state $\D_i$. Algorithm~1 summarises one step, and \cref{tab:supp_online_joint} compares it with the all-view decoding used for the
main tables.

\paragraph{Relation to the main paper.} The streaming experiments of the main paper use $K$ in a different sense: the
full memory is kept and the downstream decoding is restricted to the $K$ most recent observations; its 128-frame
numbers ($19.40$\,dB albedo PSNR for $K{=}4$, $19.44$\,dB for $K{=}8$) come from that setting. In this supplement, $K$ is
the memory window, and the online results keep the full memory and decode only the current frame, \ie $K{=}1$ in the
sense of the main paper; this gives $18.98$\,dB at 128 frames (\cref{tab:supp_stream}).

\begin{figure}[t]
\centering
\fbox{\begin{minipage}{0.95\linewidth}\small\raggedright
\textbf{Algorithm 1:} one online step.\\[2pt]
\textbf{Input:} image $\mathbf{I}_i$, memory $\M_{i-1}$, memory window $K$.\\
\textbf{Output:} PBR point cloud of frame $i$, memory $\M_i$.
\begin{enumerate}\setlength{\itemsep}{1pt}
  \item Encode: $\E^{\mathrm{M}}_i,\E^{\mathrm{D}}_i,\E^{\mathrm{R}}_i$ from $\mathbf{I}_i$.
  \item Fuse: $\Et_i=\textsc{Fuse}(\E^{\mathrm{M}}_i,\E^{\mathrm{D}}_i,\E^{\mathrm{R}}_i)$ \hfill(\cref{eq:supp_fuse})
  \item Decode $\Et_i$ against the entries of the $K$ most recent frames in $\M_{i-1}$ to obtain $\D_i$. \hfill(\cref{sec:supp_memory})
  \item Write: $\mathbf{Z}_i$ and $\M_i=[\M_{i-1};\mathbf{Z}_i]$. \hfill(\cref{eq:supp_memwrite})
  \item 3D: $(\mathbf{X}^{\mathrm{global}}_i,\mathbf{X}^{\mathrm{local}}_i,\mathbf{C}_i)=\textsc{Head}^{\mathrm{3D}}(\D_i)$.
  \item PBR: $(\mathbf{A}_i,\boldsymbol{\rho}_i,\boldsymbol{\mu}_i,\mathbf{N}_i)=\textsc{Head}^{\mathrm{PBR}}(\D_i,\E^{\mathrm{R}}_i)$. \hfill(\cref{eq:supp_pbrhead})
  \item Rotate $\mathbf{N}_i$ to the global frame and emit the points of frame $i$. \hfill(\cref{sec:supp_head3d})
\end{enumerate}
\end{minipage}}
\end{figure}

\begin{table}[t]
\centering\footnotesize
\setlength{\tabcolsep}{3pt}
\begin{tabularx}{\linewidth}{@{}l >{\raggedright\arraybackslash}X >{\raggedright\arraybackslash}X@{}}
\toprule
& Online (Algorithm~1) & All-view decoding (main tables)\\
\midrule
Memory write & frame $i$ at step $i$ & all frames, in order\\
Decoding & frame $i$ once, against $\M_{i-1}$ & all frames, against the full memory\\
Output of frame $i$ & fixed at step $i$ & depends on all frames\\
Cost per new frame & one decode; grows with the memory & re-decodes every frame\\
\bottomrule
\end{tabularx}
\caption{\textbf{Online step versus all-view decoding.}}
\label{tab:supp_online_joint}
\end{table}

\subsection{3D head}
\label{sec:supp_head3d}
The 3D head of Eq.~(5) of the main paper follows MUSt3R~\cite{cabon2025must3r} (its linear head, trained with the decoder): it predicts global and local
pointmaps and a confidence, and the camera of view $i$, fitted between the two (Umeyama), rotates $\mathbf{N}_i$ into the
shared frame.

\subsection{Training losses}
\label{sec:supp_training}
The total objective is Eq.~(7) of the main paper,
\begin{equation}
\begin{aligned}
\mathcal{L}=\mathcal{L}_{\mathrm{3D}}&+\lambda_A\mathcal{L}_A+\lambda_N\mathcal{L}_N\\
&+\lambda_\rho\mathcal{L}_\rho+\lambda_\mu\mathcal{L}_\mu,
\end{aligned}
\label{eq:supp_loss}
\end{equation}
with $\lambda_A=1.5$ and $\lambda_N=\lambda_\rho=\lambda_\mu=1$ in the final model. Each PBR loss is computed over its valid
pixels (the PBR valid mask of the training data, \cref{sec:supp_data}) and normalised by their number, and each has an
additional multi-scale image-gradient matching term (weight $1$).
\begin{itemize}
  \item $\mathcal{L}_{\mathrm{3D}}$: the 3D loss of MUSt3R~\cite{cabon2025must3r}, a confidence-weighted regression of the
  global and local pointmaps $\mathbf{X}^{\mathrm{global}}_i$ and $\mathbf{X}^{\mathrm{local}}_i$ ($\alpha=0.2$, log space).
  \item $\mathcal{L}_A$ (albedo): $L_1$ in sRGB, split into a luminance term and a chromaticity term (weight $0.67$); the
  chromaticity term is down-weighted on dark ground-truth pixels by $\mathrm{clip}(Y_{\mathrm{gt}}/0.1,0,1)^2$. A per-view
  mean-level term (weight $1$) and a term on albedo relative to its trimmed mean in specular regions (weight $0.3$) are
  added, and achromatic ground-truth pixels are weighted $3{\times}$.
  \item $\mathcal{L}_N$ (normal): the cosine loss, i.e.\ the negative cosine between predicted and ground-truth normals.
  \item $\mathcal{L}_\rho$ (roughness): $L_1$ plus a quantile term (weight $0.5$) and a logit-space term (weight $0.1$).
  \item $\mathcal{L}_\mu$ (metallicity): $L_1$; metallic ground-truth pixels and dark pixels ($Y<0.05$) are weighted
  $3{\times}$.
\end{itemize}
\paragraph{Schedule.}
Training proceeds in stages that start from the previous stage's weights.
The model is initialised from MUSt3R (encoder, decoder, 3D head) and MVInverse (DPT heads); $\E^{\mathrm{D}}$ uses the released DINOv3 weights. In the earlier stages, the memory decoder, the fusion terms and the PBR heads
are trained together, with 3--8 views per sample at 384--720\,px. In the final stage, the encoders and the
ResNeXt and fusion-MLP terms are frozen; the memory decoder, the 3D head, the DINOv3 term and the PBR path (the
adapters and the four DPT heads) are trained.
\Cref{tab:supp_train} lists the settings of the final stage.

\begin{table}[t]
  \centering\small
  \setlength{\tabcolsep}{4pt}
  \begin{tabularx}{\linewidth}{@{}l Y@{}}
    \toprule
    Steps & 5000, on 3 GPUs\\
    Optimiser & AdamW, peak LR $10^{-4}$, weight decay $0.05$\\
    LR schedule & 10\,\% linear warm-up, cosine decay to $10^{-5}$; per-module LR multipliers\\
    Gradient clipping & per module, max norm $1.0$\\
    Views per sample & a mix of two resolution modes: $384$\,px square, $V\in[3,8]$, 8 images/GPU;\newline
                       $512$\,px, $V{=}6$, 6 images/GPU\\
    PBR gradients & on 4 random views per sample; geometry on all views\\
    Precision & fp16 autocast\\
    Hardware & 3 $\times$ Quadro RTX 8000 (48\,GB)\\
    Data & HSSD, InteriorVerse, Infinigen, ABO\\
    \bottomrule
  \end{tabularx}
  \caption{\textbf{Final training stage} of Invers3R (RGB). The RGB--NIR model uses the same settings.}
  \label{tab:supp_train}
\end{table}

\subsection{RGB--NIR extension}
\label{sec:supp_nir}
In the RGB--NIR model every encoder also runs on the NIR image, giving $\E^{\mathrm{M}}_{i,\mathrm{NIR}}$,
$\E^{\mathrm{D}}_{i,\mathrm{NIR}}$ and $\E^{\mathrm{R}}_{i,\mathrm{NIR}}$, and Eq.~(8) of the main paper mixes each RGB feature
with its NIR counterpart through an MLP on their concatenation, $\textsc{Mix}^{x}\big(\E^{x}_i,\E^{x}_{i,\mathrm{NIR}}\big)$ for
$x\in\{\mathrm{M},\mathrm{D},\mathrm{R}\}$. We detail how each mixer is implemented. For ResNeXt the mixed pyramid
replaces the RGB pyramid; for MUSt3R and DINOv3 the mixed features enter the fused token through $\textsc{Fuse}$:
\begin{equation}
\begin{aligned}
\Et_i \;=\; \E^{\mathrm{M}}_i
 &+ g_{\mathrm{D}}\,\Lin\!\big(\LN\,\E^{\mathrm{D}}_i\big)\\
 &+ \boldsymbol{\gamma}_{\mathrm{R}}\odot\LN\,\Lin\!\big(\Pool(\widehat{\E}^{\mathrm{R}}_i)\big)\\
 &+ \underbrace{\MLP_{\mathrm{F}}\!\big([\E^{\mathrm{M}}_i;\Pool(\widehat{\E}^{\mathrm{R}}_i)]\,;\,\E^{\mathrm{M}}_{i,\mathrm{NIR}}\big)}_{\textsc{Mix}^{\mathrm{M}}}\\
 &+ \underbrace{\mathbf{g}_{\mathrm{N}}\odot\textsc{NirFuse}(\mathbf{n}_i)}_{\textsc{Mix}^{\mathrm{D}}},
\end{aligned}
\label{eq:supp_fuse_nir}
\end{equation}
where $\widehat{\E}^{\mathrm{R}}_i=\textsc{Mix}^{\mathrm{R}}(\E^{\mathrm{R}}_i,\E^{\mathrm{R}}_{i,\mathrm{NIR}})$ also replaces
$\E^{\mathrm{R}}_i$ in the PBR-head bypass. The RGB--NIR model is initialised from the RGB model and trained with the same
schedule.

\paragraph{$\textsc{Mix}^{\mathrm{M}}$ (MUSt3R).} The NIR image, replicated to three channels, is encoded by the same
MUSt3R encoder. $\MLP_{\mathrm{F}}$ keeps its RGB weights ($W_1\in\mathbb{R}^{1024\times4864}$,
$W_2\in\mathbb{R}^{1024\times1024}$, 6.0M) and takes the NIR tokens as an additional input through a projection
$W_{\mathrm{NIR}}\in\mathbb{R}^{1024\times1024}$ added to its first layer,
\begin{equation}
\begin{aligned}
\mathbf{h}_i&=W_1\,\LN(\mathbf{x}_i)+W_{\mathrm{NIR}}\,\LN(\E^{\mathrm{M}}_{i,\mathrm{NIR}}),\\
\MLP_{\mathrm{F}}(\mathbf{x}_i;\E^{\mathrm{M}}_{i,\mathrm{NIR}})&=W_2\,\mathrm{GELU}(\mathbf{h}_i),
\end{aligned}
\label{eq:supp_mixm}
\end{equation}
with $\mathbf{x}_i=[\E^{\mathrm{M}}_i;\Pool(\widehat{\E}^{\mathrm{R}}_i)]$ (biases omitted). There is no gate.

\paragraph{$\textsc{Mix}^{\mathrm{D}}$ (DINOv3).} A NIR branch of the DINOv3 encoder (a one-channel patch stem, a modality
embedding and bottleneck adapters of width 64 after the last four blocks) gives $\E^{\mathrm{D}}_{i,\mathrm{NIR}}\in\mathbb{R}^{N\times1024}$.
Together with the pooled NIR pyramid it forms a NIR term that is added to the fused token behind a zero-initialised
per-channel gate $\mathbf{g}_{\mathrm{N}}\in\mathbb{R}^{1024}$:
\begin{equation}
\begin{aligned}
\textsc{NirFuse}(\mathbf{n}_i)&=\LN\big(W_2\,\mathrm{GELU}(W_1\,\LN(\mathbf{n}_i))\big),\\
\mathbf{n}_i&=\big[\E^{\mathrm{D}}_{i,\mathrm{NIR}};\Pool(\E^{\mathrm{R}}_{i,\mathrm{NIR}})\big],
\end{aligned}
\label{eq:supp_nirfuse}
\end{equation}
with $\mathbf{n}_i\in\mathbb{R}^{N\times4864}$, $W_1\in\mathbb{R}^{1024\times4864}$ and $W_2\in\mathbb{R}^{1024\times1024}$
(biases omitted).

\paragraph{$\textsc{Mix}^{\mathrm{R}}$ (ResNeXt).} The same ResNeXt encodes the NIR image, and each pyramid level
$s=1,\dots,4$ is mixed by a residual block that keeps its shape:
\begin{equation}
\begin{aligned}
\widehat{\E}^{\mathrm{R},s}_i
=\;&\E^{\mathrm{R},s}_i+C^s_2\,\mathrm{GELU}\big(C^s_1\,\mathbf{r}^s_i\big),\\
\mathbf{r}^s_i=\;&\big[\E^{\mathrm{R},s}_i;\E^{\mathrm{R},s}_{i,\mathrm{NIR}}\big],
\end{aligned}
\label{eq:supp_mixr}
\end{equation}
where $C^s_1$ and $C^s_2$ are $1{\times}1$ convolutions mapping $2c\to c/2$ and $c/2\to c$ channels.

During training, NIR images are mixed with an ambient component with
probability $0.7$ (scale in $[0,1.5]$).

\begin{table}[t]
  \centering\footnotesize
  \setlength{\tabcolsep}{2.5pt}
  \begin{tabularx}{\linewidth}{@{}>{\raggedright\arraybackslash}X r c c@{}}
    \toprule
    Module & Params & RGB & \makecell{RGB--\\NIR}\\
    \midrule
    MUSt3R encoder & 303.1M & F & F\\
    DINOv3 ViT-L/16 ($\E^{\mathrm{D}}$) & 303.1M & F & F\\
    ResNeXt-101 & 86.7M & F & F\\
    \midrule
    $\textsc{Fuse}$: DINOv3 term & 4.2M & T & T\\
    $\textsc{Fuse}$: ResNeXt term & 3.9M & F & F\\
    $\textsc{Fuse}$: $\MLP_{\mathrm{F}}$ & 6.0M & F & T\\
    NIR mixers$^\dagger$ & 16.2M & -- & T\\
    \midrule
    Memory decoder + 3D head & 120.3M & T & T\\
    \midrule
    Adapters $\mathrm{Lin}_\ell$ & 6.3M & T & T\\
    DPT heads $\mathbf{A},\boldsymbol{\rho},\boldsymbol{\mu},\mathbf{N}$ & $4\times36.1$M & T & T\\
    \bottomrule
  \end{tabularx}
  \caption{\textbf{Modules and parameters} at inference. $^\dagger$$W_{\mathrm{NIR}}$, pyramid mixer, NIR stem branch and $\textsc{NirFuse}$. F: frozen in the final stage, T: trained in the final stage.
  Frozen in the final stage does not mean pretrained only: the fusion terms were trained in earlier
  stages. Auxiliary DPT heads (depth, shading, specular fraction, glass) and the training-only target-view branch are not listed.}
  \label{tab:supp_params}
\end{table}

\section{Dataset}
\label{sec:supp_data}
The model is trained on rendered sequences from four sources.
HSSD, ABO and Infinigen frames are path-traced takes: a camera path through one scene under one
lighting variant, so consecutive frames form a video sequence. InteriorVerse provides views of a
scene rather than a continuous path. Every frame carries linear RGB, albedo, roughness, metallicity,
a shading normal and depth. We also provide a PBR valid mask per frame, which marks the pixels whose material
ground truth is reliable; pixels with unsupported material mappings or missing textures are masked out.
\Cref{fig:supp_data_infinigen,fig:supp_data_hssd,fig:supp_data_abo,fig:supp_data_iv} show training samples
(five for our Infinigen-based data, two for each other source). Each row gives three consecutive frames of the rendered stream and the
ground truth of the middle frame.

\paragraph{Splits.} Every source is split by scene (seeded), so no scene appears in more than one split.
The quantitative results of the main paper use a fixed evaluation set of
47 takes from scenes that are in none of the training splits: 21 HSSD takes from validation and test scenes and 26
Infinigen takes from scenes kept out of all splits. The first 10 frames of each take are used (470 frames,
\cref{sec:supp_protocol}). The small set keeps the comparison with the diffusion-based baselines, which take tens of
seconds per frame, tractable.

\paragraph{HSSD material labels.} HSSD assets carry glTF materials whose roughness and metallicity are often missing or
set to defaults, so each material slot is labelled by the first rule that applies (\cref{tab:supp_hssd_labels}):
authored values (texture or factor), a material registry that binds recognised surfaces to measured roughness
(MatSynth, CC0) and metallicity for metals, a surface-taxonomy prior, or keyword lexicons on the material name and
metadata. Albedo is always the asset's own base colour. About half of the slots (48\%) use authored values; slots with
only a generic fallback (1.5\%) are excluded from the PBR valid mask, and inferred labels get a lower loss weight
($0.7$).

\begin{table}[t]
\centering\footnotesize
\setlength{\tabcolsep}{3pt}
\begin{tabular}{@{}l r@{}}
\toprule
Label source (roughness, metallicity) & Slots\\
\midrule
Authored glTF texture & 16.1\%\\
Authored glTF factor & 32.3\%\\
Material registry (measured roughness) & 28.7\%\\
Material-name lexicon & 10.5\%\\
Surface-taxonomy prior & 9.5\%\\
Metadata lexicon & 1.3\%\\
Generic fallback (masked out) & 1.5\%\\
\bottomrule
\end{tabular}
\caption{\textbf{Provenance of the HSSD roughness and metallicity labels} over the 113{,}656 material slots of the
training scenes (counted once per scene).}
\label{tab:supp_hssd_labels}
\end{table}

\newcommand{\datafig}[4][three consecutive frames of one take]{%
\begin{figure*}[t]
\centering
\includegraphics[width=\textwidth]{fig_dataset_#2.pdf}
\caption{#3. Left: the rendered stream, #1.
Right: ground truth of the middle frame. Depth uses a per-sample log scale (bright is near). PBR valid mask:
white marks pixels with reliable material ground truth.}
\label{#4}
\end{figure*}}
\datafig{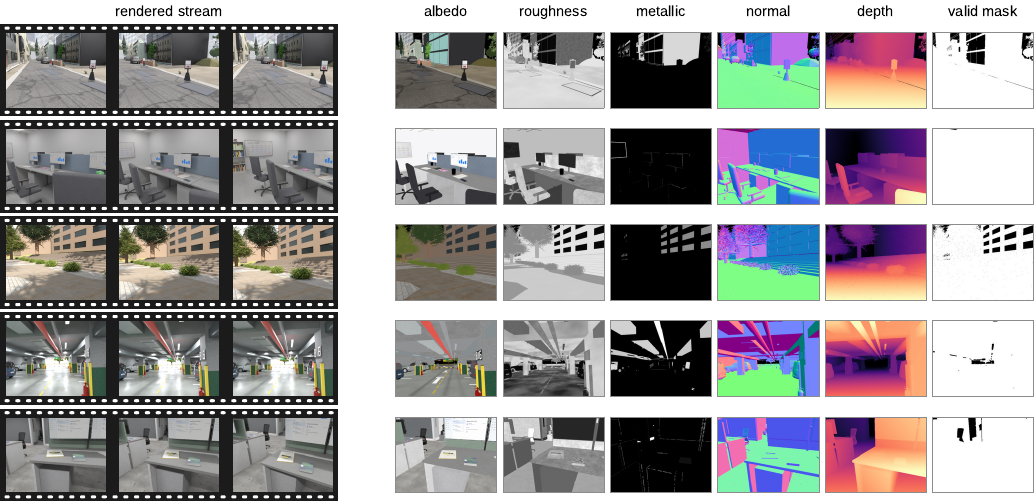}{Our Infinigen-based data}{fig:supp_data_infinigen}
\datafig{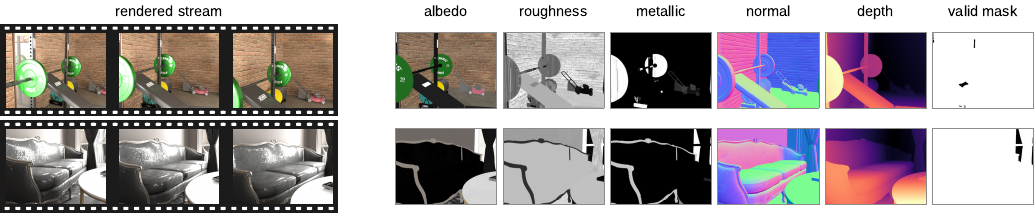}{HSSD training samples}{fig:supp_data_hssd}
\datafig{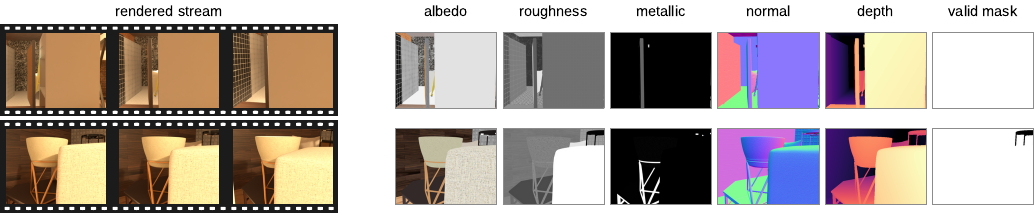}{ABO training samples}{fig:supp_data_abo}
\datafig[three nearby views of one scene]{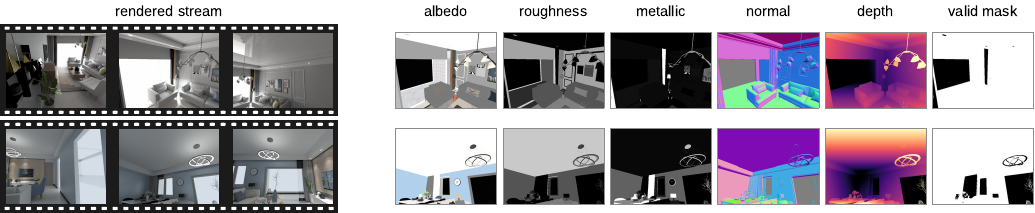}{InteriorVerse training samples}{fig:supp_data_iv}

\subsection{NIR training data}
\label{sec:supp_nir_data}
None of our sources provides measured NIR reflectance, so the NIR inputs used for training are an approximation:
each surface gets a stand-in NIR albedo, and the NIR image is rendered with a flash next to the camera. The purpose is to
teach the model how a camera-mounted NIR flash behaves (inverse-square falloff, shading that follows geometry and
does not depend on scene light), not to reproduce true spectral reflectance. The stand-in albedos are therefore
not NIR ground truth, and we do not evaluate NIR albedo against them.

\paragraph{NIR reflectance.} Three rules are used, depending on the source.
\begin{itemize}
  \item \emph{HSSD and Infinigen} use a monotone lift of the visible luminance. For a linear RGB albedo $\mathbf{a}$ with Rec.~601
luma $L=0.299a_r+0.587a_g+0.114a_b$,
\begin{equation}
\rho_{\mathrm{NIR}} \;=\; \operatorname{clip}\!\Big(\rho_0\,\big(L/\rho_0\big)^{\gamma},\,0,\,1\Big)
\label{eq:supp_pseudo_nir}
\end{equation}
with $\rho_0=0.5$ and $\gamma=0.75$.
The map preserves the order of materials, and $\gamma<1$ compresses contrast toward $\rho_0$, as most indoor dielectrics
reflect more evenly at 850\,nm than in the visible; the anchor $\rho_0$ keeps the overall NIR level matched to the
visible band.
  \item \emph{ABO} objects get a per-class prior: the product type is mapped to one of 18 material classes
(\eg wood, dyed fabric, ceramic, printed surface, plastic), each with a mean reflectance $\mu_c$ at 854\,nm taken from
spectral libraries (ECOSTRESS~\cite{meerdink2019ecostress}, LOPEX) or set by hand, and
\begin{equation}
\begin{aligned}
\rho_{\mathrm{NIR}}(\mathbf{x})=\operatorname{clip}\!\Big(&\mu_c\big(1+\alpha_c\,(L(\mathbf{x})/\tilde L_c-1)\big),\\
&0,\ 0.95\Big),
\end{aligned}
\label{eq:supp_class_nir}
\end{equation}
where $\tilde L_c$ is the median luma of the object and $\alpha_c<1$ sets how much of the visible texture carries over.
Metals and glass get no diffuse NIR albedo; their response comes from the specular lobe.
  \item \emph{InteriorVerse} uses
$\rho_{\mathrm{NIR}}=\operatorname{clip}(0.178+0.589\,L^{2},0,0.95)$ (Rec.~709 luma), fitted so that its
distribution matches the class-prior population.
\end{itemize}

\paragraph{Flash.} The flash is a small spot light just below the lens, pointing along the optical axis, with
inverse-square falloff: $12$\,W, $8$\,cm below the lens and a $1.35$\,rad cone for HSSD, and $40$\,W, $10$\,cm below
the lens and a $30^\circ$ cut-off for Infinigen. HSSD and Infinigen are path-traced with the scene lights as well; the
flash is rendered as its own light group, so the flash-only image and the passive NIR from the scene lights
(scaled by $0$ for LED, $0.45$ for incandescent and $0.75$ for daylight sources) are available separately.

\paragraph{InteriorVerse.} InteriorVerse comes with G-buffers only, so its NIR flash image is an image-space
approximation: a $20$\,mm disc emitter $80$\,mm below the lens, integrated with 9 samples, shades each pixel with
GGX direct lighting from its depth, normal, roughness and NIR albedo, with $1/r^2$ falloff. Visibility is not
modelled: there are no cast shadows, interreflections or environment reflections. The exposure is set so that a
surface at $3$\,m reads mid-grey; surfaces closer than about $1$\,m saturate and beyond about $5$\,m are dark.

\paragraph{Augmentation.} During training, the NIR input is (1) mixed with passive NIR, $\mathbf{I}_{\mathrm{NIR}}=
\mathbf{I}_{\mathrm{flash}}+a\,\mathbf{I}_{\mathrm{passive}}$ with $a\sim\mathcal{U}[0,1.5]$ in $70\%$ of the samples
(where a passive image exists); (2) corrupted with shot and read noise, each with a level drawn from
$\mathcal{U}[10^{-4},10^{-3}]$, in linear light; (3) auto-exposed (gain to put the $99$th percentile at $0.9$, at most
$16\times$, smoothed over the stream) with a gamma drawn from $\mathcal{U}[0.85,1.15]$; and (4) quantised to 8-bit sRGB.

\paragraph{Limitations.} The stand-in reflectance has no true spectral behaviour (\eg dyes or inks that turn
transparent at 850\,nm are only covered by the ABO class prior), and the InteriorVerse images miss shadows. We therefore
judge NIR only by how it changes the PBR maps and depth predicted against RGB ground truth
(\cref{sec:supp_nir_eval}), never by the stand-in NIR albedo itself.

\begin{figure}[t]
\centering
\includegraphics[width=\linewidth]{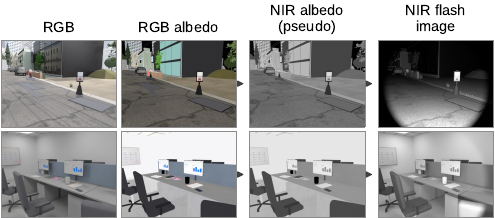}
\caption{NIR training data on Infinigen. The RGB albedo is mapped to a pseudo NIR albedo, which the renderer uses to
path-trace the NIR flash image.}
\label{fig:supp_nir_data}
\end{figure}

\subsection{RGB versus RGB--NIR}
\label{sec:supp_nir_eval}
The RGB versus RGB--NIR comparison of the main paper uses the 47 held-out evaluation takes (first 10 frames) in two
conditions. \emph{Clean} uses the rendered RGB as is. \emph{Dark} lowers the RGB exposure by $6$\,EV in linear light and
re-quantises it to 8 bits, $\mathbf{I}'=q_8\big(\mathrm{sRGB}(2^{-6}\,\mathrm{lin}(\mathbf{I}))\big)$, while the NIR
flash image is unchanged; it is applied to all 47 takes, with no selection.

\section{Evaluation}
\label{sec:supp_protocol}

\subsection{Inverse rendering}
\label{sec:supp_eval_ir}
\paragraph{Metrics.} Each view is scored on its valid pixels, \ie pixels with valid geometry and a valid PBR
label (the PBR valid mask of \cref{sec:supp_data}). Albedo: PSNR in sRGB with peak 1. Roughness and metallicity: mean
absolute error. Normal: mean angular error in degrees, in the camera frame. Scores are averaged over the views of a
take and then over takes, so every take has the same weight.

\paragraph{Setting.} \Cref{tab:supp_protocol} lists, for every quantitative result of the main paper, the evaluation
data, the input length, the inference mode and the outputs that are scored. Results in this supplement that do not
appear in the main paper (marked \emph{additional}) use the same data and metrics unless stated otherwise.
All quantitative comparisons in Tabs.~1 and~2 of the main paper uniformly use the first 10 frames of each take; the
mention of eight input images in Sec.~5.1 of the main paper is a typo.

\begin{table*}[t]
\centering\footnotesize
\setlength{\tabcolsep}{4pt}
\begin{tabularx}{\textwidth}{@{}l Y Y Y Y Y@{}}
\toprule
Experiment & Data / \#sequences & Input length & Inference mode / $K$ & Scored output & Aggregation\\
\midrule
PBR comparison & 47 held-out takes (21 HSSD, 26 Infinigen) & first 10 frames & all-view (non-streaming) decoding of the 10 frames & final PBR maps of every frame & mean over views per take, then over takes\\
Geometry comparison & same 47 takes & first 10 frames & all-view decoding & depth and points of every frame & per take after one Sim(3) alignment, then over takes\\
Streaming cost & one held-out HSSD stream & up to 128 frames & online ($K=\mathrm{all}$); all-view decoding & time and peak GPU memory per update (bf16, RTX~3090) & per update\\
Streaming context & same 47 takes & first $N\in\{1,4,8,10\}$ frames and the whole take & all-view decoding of the $N$ frames; online with full memory & frame 0 (fixed target), frame $N{-}1$ (latest) and all $N$ frames & mean over takes\\
Module ablation & same 47 takes; each arm with the same initialisation, data and schedule & first 10 frames & all-view decoding & final PBR maps and depth & mean over views per take, then over takes (absolute values)\\
RGB vs.\ RGB--NIR & same 47 takes, clean and dark & first 10 frames & all-view decoding & final PBR maps and depth & mean over views per take, then over takes\\
\bottomrule
\end{tabularx}
\caption{\textbf{Evaluation protocol} of the main-paper experiments.}
\label{tab:supp_protocol}
\end{table*}

\paragraph{Baselines.}
\label{sec:supp_baselines}
All baselines are fine-tuned from their released weights on one shared training set of 1000 windows of 3--8 views
(3906 views): 601 from HSSD, 161 from Infinigen, 189 from ABO and 49 from an additional set of USD scenes; there is no
InteriorVerse. Methods that predict one view at a time skip the 44 views with less than $50\%$ valid ground truth (3862
views). Each method makes \emph{one pass} over the set, so the number of steps equals the number of windows (or views
for per-view methods). All runs use AdamW with weight decay 0.05, a $5\%$ warmup followed by a cosine schedule, gradient
clipping at 1.0, bf16 autocast and seed 0; learning rates were not tuned per method. Each method is trained with the loss of its official code, computed on valid pixels only (diffusion latents of invalid pixels are masked). \Cref{tab:supp_baselines}
lists the fine-tuning settings and \cref{tab:supp_baselines_test} the test-time settings. This short fine-tune
tests how released weights adapt to our data, not full-scale retraining.

\begin{table*}[t]
\centering\footnotesize
\setlength{\tabcolsep}{3pt}
\begin{tabularx}{\textwidth}{@{}l l >{\raggedright\arraybackslash}X l r c@{}}
\toprule
Method & Released checkpoint & Trained part & LR & Steps & Res.\\
\midrule
MVInverse & mvinverse & decoder and PBR heads & $10^{-5}$ / $10^{-4}$ heads & 1000 & 518\\
RGB$\leftrightarrow$X & rgb-to-x & full UNet & $10^{-5}$ & 3862 & 512\\
Marigold-IID & iid-appearance-v1-1, normals-v1-1 & full UNet, two runs & $10^{-5}$ & 966 each & 512\\
IDArb & IDArb & LoRA, rank 64 (19.7M) & $10^{-4}$ & 993 & 512\\
DiffusionRenderer & inverse-svd & LoRA, rank 64 incl.\ temporal (26.6M) & $10^{-4}$ & 993 & 512\\
\midrule
VGGT & VGGT-1B & last 12 of 24 aggregator blocks, depth and point heads & $10^{-5}$ / $10^{-4}$ heads & 1000 & 378\\
MUSt3R & MUSt3R\_512 & decoder and heads & $10^{-5}$ / $10^{-4}$ heads & 1000 & 384\\
CUT3R & cut3r\_512\_dpt & decoder, state and heads (TBPTT 4) & $10^{-6}$ / $10^{-5}$ heads & 1000 & 384\\
\bottomrule
\end{tabularx}
\caption{\textbf{Baseline fine-tuning.} Top: PBR baselines; bottom: geometry baselines.
One pass over the 1000 shared windows; the remaining parts (encoders, camera heads) are frozen. CUT3R uses a $10\times$
lower learning rate because it diverged at $10^{-5}$. IDArb and DiffusionRenderer skip 7 windows that do not fit
their view grouping.}
\label{tab:supp_baselines}
\end{table*}

\begin{table}[t]
\centering\footnotesize
\setlength{\tabcolsep}{3pt}
\begin{tabularx}{\linewidth}{@{}l >{\raggedright\arraybackslash}X@{}}
\toprule
Method & Test-time setting (first 10 frames, $384\times384$ input)\\
\midrule
MVInverse & 10 views jointly; resized internally to 378\\
RGB$\leftrightarrow$X & per image, 50 DDIM steps, 384\\
Marigold-IID & per image, 4 steps, 384\\
IDArb & chunks of 12 views, 50 steps, 384\\
DiffusionRenderer & 24-frame chunks (overlap 6), 20 steps, 384\\
VGGT & 10 views jointly; resized internally to 378\\
MUSt3R & linear-sequence memory, 384, bf16\\
CUT3R & online in capture order, 384, fp32\\
Invers3R & all-view decoding of the 10 views (non-streaming), 384, fp32\\
\bottomrule
\end{tabularx}
\caption{\textbf{Test-time settings} of the main-paper comparisons.}
\label{tab:supp_baselines_test}
\end{table}

\subsection{3D reconstruction}
\label{sec:supp_geometry}
\paragraph{Metrics.} The predicted points of a take are aligned to the ground truth with one similarity
transform (Umeyama). We report accuracy, completeness and Chamfer distance (CD, their mean) in metres, F-score at
$0.10$ and $0.25$\,m, depth AbsRel with one median scale per take, and $\delta_1$ (share of pixels with
$\max(d/\hat d,\hat d/d)<1.25$).

\paragraph{Setting.} The same 47 takes and the same all-view decoding as for inverse rendering. The geometry baselines (VGGT,
MUSt3R, CUT3R) are fine-tuned in the same way (\cref{tab:supp_baselines}, bottom).

\subsection{Module ablation}
\label{sec:supp_ablation}
Each arm of the module ablation of the main paper removes one path from the model and is retrained, not switched
off at test time. Every arm starts from the same initialisation and uses the final-stage settings of
\cref{tab:supp_train} (data, losses and optimiser), shortened to 2{,}500 steps; each is compared with a control trained
the same way without the removal. Arms that change what the memory decoder reads also train the decoder, and so does
their control. All arms are evaluated on the 47 takes (\cref{tab:supp_protocol}), with all-view decoding except for
w/o memory, which decodes each frame on its own.
\begin{itemize}
  \item \emph{w/o DINOv3}: the DINOv3 term is removed from $\textsc{Fuse}$ (\cref{eq:supp_fuse}).
  \item \emph{w/o ResNeXt}: the ResNeXt features are removed everywhere: from $\textsc{Fuse}$ and from the PBR-head bypass.
  \item \emph{w/o ResNeXt bypass}: only the ResNeXt bypass of the PBR head is removed; $\textsc{Fuse}$ is unchanged.
  \item \emph{w/o MUSt3R encoder}: the MUSt3R encoder tokens are set to zero (token positions kept), so the fused token
  carries only the DINOv3 and ResNeXt terms.
  \item \emph{w/o memory}: the memory decoder and both heads are kept, but every frame is decoded on its own, with an
  empty memory, in training and at test time.
  \item \emph{w/o appearance memory}: the DINOv3 and ResNeXt terms are not added to the fused token, so the memory
  decoder and its memory carry only the MUSt3R features; the ResNeXt features still reach the PBR head through its
  bypass.
\end{itemize}

\subsection{Results by environment}
\label{sec:supp_env}
\Cref{tab:supp_env} splits the evaluation by data source and capture condition. Each set holds takes of one source
and one condition; no scene of these sets appears in any training split. Each take is the first 10 frames of one camera path, except for
HSSD night and InteriorVerse, whose takes are 10 unordered views. Metrics and test-time settings are as above (all-view decoding for
Invers3R, the fine-tuned baselines of \cref{tab:supp_baselines}), except that pixels are masked by valid depth only, since
these sets carry no PBR validity mask (InteriorVerse has no depth: valid albedo, and no metallic labels). Dark sets are darkened by $-4$ to $-6$\,EV (plus 3 native night takes).
The table shows where Invers3R works well and where it is weaker; the top row repeats the main test set for reference.
Invers3R has the best albedo PSNR in six of the nine sets and the lowest normal error in eight. MVInverse has the
higher albedo PSNR on the two outdoor daylight sets, Infinigen outdoor day ($18.56$ vs.\ $18.06$\,dB) and ABO outdoor
($19.92$ vs.\ $18.60$\,dB). The darkened scenes hurt the per-image baselines most: the normal error of
RGB$\leftrightarrow$X rises to $33.6^\circ$ and $57.0^\circ$, against $11.7^\circ$ and $15.8^\circ$ for Invers3R. On InteriorVerse, Invers3R is behind: Marigold-IID has the
higher albedo PSNR ($18.56$ vs.\ $18.05$\,dB) and MVInverse the lower roughness and normal error ($0.165$ vs.\ $0.221$,
$10.1^\circ$ vs.\ $10.7^\circ$).

\begin{table*}[t]
\centering\footnotesize
\setlength{\tabcolsep}{3.5pt}
\begin{tabular}{@{}l l r cccc cccc@{}}
\toprule
 & & & \multicolumn{4}{c}{Albedo PSNR (dB)$\uparrow$} & \multicolumn{4}{c}{Roughness MAE$\downarrow$}\\
\cmidrule(lr){4-7}\cmidrule(l){8-11}
Source & Condition & Takes & MVInverse & Marigold-IID & RGB$\leftrightarrow$X & Invers3R & MVInverse & Marigold-IID & RGB$\leftrightarrow$X & Invers3R\\
\midrule
\multicolumn{2}{@{}l}{Main test set} & 47 & 17.90 & 16.74 & 14.96 & \textbf{18.78} & 0.164 & 0.189 & 0.243 & \textbf{0.137}\\
\midrule
HSSD & indoor day & 16 & 20.11 & 16.37 & 15.77 & \textbf{21.00} & 0.112 & 0.145 & 0.174 & \textbf{0.088}\\
 & indoor night & 10 & 17.07 & 15.22 & 13.12 & \textbf{17.59} & 0.182 & 0.217 & 0.246 & \textbf{0.158}\\
\addlinespace[2pt]
Infinigen & indoor day & 14 & 16.10 & 15.10 & 14.29 & \textbf{16.54} & 0.209 & 0.220 & 0.263 & \textbf{0.185}\\
 & indoor dark & 16 & 16.19 & 14.69 & 10.68 & \textbf{17.31} & \textbf{0.137} & 0.169 & 0.246 & 0.142\\
 & outdoor day & 15 & \textbf{18.56} & 13.42 & 14.39 & 18.06 & 0.201 & 0.212 & 0.306 & \textbf{0.145}\\
 & outdoor dark & 19 & 17.19 & 14.59 & 10.20 & \textbf{17.46} & 0.173 & 0.218 & 0.257 & \textbf{0.167}\\
\addlinespace[2pt]
ABO & indoor light & 42 & 19.16 & 16.17 & 14.89 & \textbf{20.84} & 0.120 & 0.174 & 0.228 & \textbf{0.085}\\
 & outdoor sky & 8 & \textbf{19.92} & 16.25 & 13.92 & 18.60 & 0.103 & 0.159 & 0.208 & \textbf{0.076}\\
\addlinespace[2pt]
InteriorVerse & indoor & 20 & 17.44 & \textbf{18.56} & 17.61 & 18.05 & \textbf{0.165} & 0.216 & 0.235 & 0.221\\
\midrule[\heavyrulewidth]
 & & & \multicolumn{4}{c}{Metallic MAE$\downarrow$} & \multicolumn{4}{c}{Normal error ($^\circ$)$\downarrow$}\\
\cmidrule(lr){4-7}\cmidrule(l){8-11}
Source & Condition & Takes & MVInverse & Marigold-IID & RGB$\leftrightarrow$X & Invers3R & MVInverse & Marigold-IID & RGB$\leftrightarrow$X & Invers3R\\
\midrule
\multicolumn{2}{@{}l}{Main test set} & 47 & 0.048 & 0.068 & 0.068 & \textbf{0.044} & 12.0 & 13.2 & 19.4 & \textbf{10.9}\\
\midrule
HSSD & indoor day & 16 & 0.058 & 0.066 & 0.080 & \textbf{0.046} & 8.4 & 11.2 & 13.9 & \textbf{7.6}\\
 & indoor night & 10 & 0.071 & 0.096 & 0.110 & \textbf{0.064} & 11.5 & 14.1 & 20.8 & \textbf{11.2}\\
\addlinespace[2pt]
Infinigen & indoor day & 14 & \textbf{0.070} & 0.097 & 0.088 & 0.077 & 12.1 & 15.1 & 17.5 & \textbf{11.6}\\
 & indoor dark & 16 & 0.098 & 0.108 & 0.108 & \textbf{0.094} & 12.0 & 16.7 & 33.6 & \textbf{11.7}\\
 & outdoor day & 15 & 0.047 & 0.064 & 0.054 & \textbf{0.046} & 14.4 & 19.2 & 23.8 & \textbf{13.3}\\
 & outdoor dark & 19 & 0.058 & 0.119 & 0.046 & \textbf{0.041} & 16.1 & 23.9 & 57.0 & \textbf{15.8}\\
\addlinespace[2pt]
ABO & indoor light & 42 & 0.065 & 0.092 & 0.108 & \textbf{0.051} & 12.2 & 16.3 & 19.4 & \textbf{10.8}\\
 & outdoor sky & 8 & 0.041 & 0.107 & 0.111 & \textbf{0.039} & 10.6 & 16.1 & 22.3 & \textbf{9.7}\\
\addlinespace[2pt]
InteriorVerse & indoor & 20 & -- & -- & -- & -- & \textbf{10.1} & 12.0 & 13.5 & 10.7\\
\bottomrule
\end{tabular}
\caption{\textbf{Inverse rendering by environment.} Synthetic subsets of diverse sources and lighting, with the main
test set on top. Invers3R has the lowest normal error in eight of the nine sets and the highest albedo PSNR in six.}
\label{tab:supp_env}
\end{table*}

\section{Streaming cost and long sequences}
\label{sec:supp_stream}
\begin{figure}[t]
  \centering
  \includegraphics[width=\linewidth]{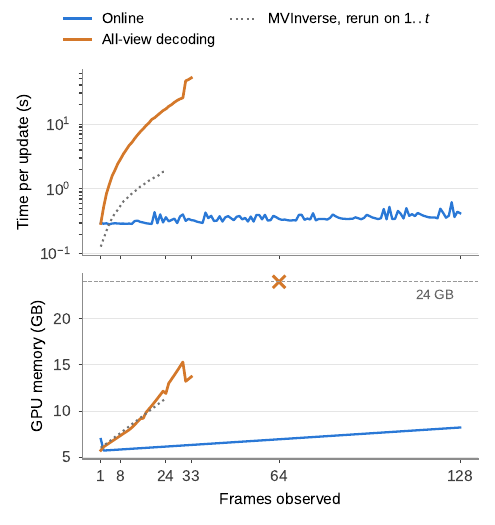}
  \caption{\textbf{Cost per update} (log scale) and peak GPU memory against the number of observed frames
  (one held-out HSSD stream, bf16, RTX~3090). Online: memory window $K=\mathrm{all}$. All-view decoding is measured up to 33 frames and runs
  out of memory at 64 frames; MVInverse on another walk.}
  \label{fig:supp_stream}
\end{figure}

\emph{Additional.} We run Invers3R on five held-out HSSD streams of 128 frames (contiguous for the first 37--43 frames,
then 5--7 camera jumps) at $384$\,px in bf16 on one RTX~3090 (24\,GB). Online inference (\cref{sec:supp_pbr}, full memory)
is causal: a prefix of length $L$ is scored on frames $0,\dots,L-1$. \emph{All-view decoding} re-decodes all frames observed so
far at every update. \Cref{tab:supp_stream} and \cref{fig:supp_stream} give quality and cost.

\begin{table}[!t]
\centering\scriptsize
\setlength{\tabcolsep}{2pt}
\begin{tabular}{@{}l ccccc@{}}
\toprule
Method & \makecell{Albedo\\$\uparrow$} & \makecell{Roughness\\$\downarrow$} & \makecell{Metallic\\$\downarrow$} & \makecell{Normal\\$\downarrow$} & \makecell{AbsRel\\$\downarrow$}\\
\midrule
Invers3R, all-view decoding & \textbf{18.78} & \textbf{0.137} & \textbf{0.044} & \textbf{10.91} & \textbf{0.074}\\
Invers3R, online & 18.62 & 0.138 & 0.049 & 11.26 & 0.090\\
\midrule
MVInverse & 17.90 & 0.164 & 0.048 & 11.97 & --\\
Marigold-IID  & 16.74 & 0.189 & 0.068 & 13.23 & --\\
IDArb  & 15.38 & 0.213 & 0.063 & 21.07 & --\\
DiffusionRenderer & 15.28 & 0.215 & 0.219 & 18.15 & --\\
RGB$\leftrightarrow$X  & 14.96 & 0.243 & 0.068 & 19.35 & --\\
\midrule
VGGT & -- & -- & -- & -- & 0.075\\
MUSt3R & -- & -- & -- & -- & 0.115\\
CUT3R & -- & -- & -- & -- & 0.127\\
\bottomrule
\end{tabular}
\caption{\textbf{Online Invers3R against the baselines.} 47 takes, first 10 frames; baseline settings follow \cref{tab:supp_baselines,tab:supp_baselines_test}.}
\label{tab:supp_online_vs_base}
\end{table}

\begin{table}[t]
\centering\footnotesize
\setlength{\tabcolsep}{2.5pt}
\begin{tabular}{@{}l cccc@{}}
\toprule
& \multicolumn{4}{c}{Albedo PSNR / normal ($^\circ$) at stream length $L$}\\
\cmidrule(l){2-5}
Mode & 8 & 24 & 64 & 128\\
\midrule
Online & 19.53 / 10.15 & 19.65 / 7.90 & 19.07 / 8.24 & 18.98 / 8.24\\
All-view decoding & 19.22 / 10.09 & 19.36 / 7.28 & OOM & OOM\\
\midrule
& \multicolumn{4}{c}{Cost per update at $L=128$}\\
\cmidrule(l){2-5}
Mode & time & memory & \multicolumn{2}{c}{total over 128 frames}\\
\midrule
Online & 0.42\,s & 8.2\,GB & \multicolumn{2}{c}{46\,s}\\
All-view decoding & \multicolumn{4}{c}{17.0\,s and 11.8\,GB at $L{=}24$; out of memory at $L{=}64$}\\
\bottomrule
\end{tabular}
\caption{\textbf{Long streams} (5 HSSD streams of 128 frames, RTX~3090, bf16). Online: memory window $K=\mathrm{all}$.}
\label{tab:supp_stream}
\end{table}

\begin{figure}[t]
  \centering
  \includegraphics[width=\linewidth]{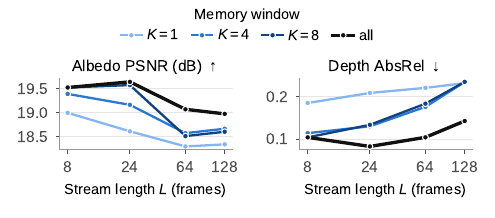}
  \caption{\textbf{Memory window.} Each decoder block attends only to the memory of the $K$ most recent frames
  (all: full memory). Five HSSD streams of 128 frames.}
  \label{fig:supp_kmem}
\end{figure}

\paragraph{Memory window.}
Online inference keeps every written frame in the memory $\M_{i-1}$. To test whether this matters, we restrict
every decoder block to the memory of the $K$ most recent frames (same streams). \Cref{fig:supp_kmem}
shows that a short memory is enough for short prefixes but loses albedo and depth accuracy as the stream grows:
at $L{=}128$, the full memory gives $18.98$\,dB albedo PSNR and AbsRel $0.143$, against $18.60$\,dB / $0.234$ for
$K{=}8$, $18.66$\,dB / $0.234$ for $K{=}4$ and $18.34$\,dB / $0.231$ for $K{=}1$.

\paragraph{Cost.} Update latency remains approximately stable over the tested 128 frames, while GPU memory usage increases
with the accumulated memory. All-view decoding runs out of memory at 64 frames on 24\,GB.

\paragraph{Long trajectories.} Online geometry drifts on long streams with camera jumps: depth AbsRel grows from
$0.083$ at $L{=}24$ to $0.143$ at $L{=}128$.

\paragraph{Online vs.\ all-view decoding.} On the 10-frame evaluation set, online inference is close to all-view decoding of
the main tables ($18.62$ vs.\ $18.78$\,dB albedo, $11.26^\circ$ vs.\ $10.91^\circ$ normal error), and in geometry: CD $0.260$
vs.\ $0.255$\,m and depth AbsRel $0.090$ vs.\ $0.074$ on the same 47 takes. Run online, Invers3R still outperforms every PBR baseline in albedo, roughness and normals (metallic error is on par with
MVInverse), although the baselines see the 10 frames jointly or per image (\cref{tab:supp_online_vs_base}).
\clearpage
{
    \small
    \bibliographystyle{ieeenat_fullname}
    \bibliography{references}
}